\documentclass[10pt,twocolumn,letterpaper]{article}

\usepackage[review]{cvpr}      

\newcommand{\figuredir}{figures_small}

\usepackage[T1]{fontenc}
\usepackage[utf8]{inputenc}
\usepackage{microtype}
\usepackage{tikz}
\usetikzlibrary{arrows.meta}
\usepackage{colortbl}
\usepackage{placeins}
\usepackage{adjustbox}

\newcommand{\experimentplaceholder}{%
  \fbox{\parbox[c][.91\linewidth][c]{\dimexpr\linewidth-2\fboxsep-2\fboxrule\relax}{\centering\scriptsize Image pending}}%
}
\newcommand{\experimentimage}[1]{%
  \IfFileExists{#1}{%
    \ifnum\pdffilesize{#1}>0\relax
      \ifcsname invalidexperimentimage@\pdfmdfivesum file {#1}\endcsname
        \experimentplaceholder
      \else
        \includegraphics[width=\linewidth,height=\linewidth,keepaspectratio]{#1}%
      \fi
    \else
      \experimentplaceholder
    \fi
  }{\experimentplaceholder}%
}

\newcommand{\clip}{\operatorname{clip}}
\newcommand{\Upsample}{\operatorname{Upsample}}
\newcommand{\prox}{\operatorname{prox}}
\DeclareMathOperator*{\argmin}{arg\,min}

\newlength{\panelwidth}
\definecolor{regioncore}{HTML}{FF3CBD}
\definecolor{regionband}{HTML}{00E5FF}
\definecolor{cropbox}{HTML}{EEB430}

\newcommand{\regionpanel}[2]{%
  \begin{tikzpicture}[x=\panelwidth,y=\panelwidth]
    \node[anchor=south west,inner sep=0] at (0,0) {\includegraphics[width=\panelwidth]{#1}};
    #2
  \end{tikzpicture}}
\newcommand{\evidencepanel}[2]{%
  \begin{tikzpicture}[x=\panelwidth,y=\panelwidth]
    \node[anchor=south west,inner sep=0] at (0,0) {\includegraphics[width=\panelwidth]{#1}};
    \node[anchor=south west,inner sep=0,opacity=.7] at (0,0) {\includegraphics[width=\panelwidth]{#2}};
  \end{tikzpicture}}

\definecolor{cvprblue}{rgb}{0.21,0.49,0.74}
\usepackage[pagebackref,breaklinks,colorlinks,allcolors=cvprblue]{hyperref}

\def\confName{CVPR}
\def\confYear{2027}

\title{PB-Flow: Preserving Background via Spatial Proximal Control for Flow-Based Local Image Editing}

\author{
 Enze Jiang \\
  School of Mathematical Sciences\\
  Shanghai Jiao Tong University\\
  Shanghai, China \\
  \texttt{geguojia@sjtu.edu.cn} \\
   \and
 Jinwei He \\
  School of Mathematical Sciences\\
  Shanghai Jiao Tong University\\
  Shanghai, China \\
  \texttt{hjw10086@sjtu.edu.cn} \\
   \and
 Zheng Ma \\
  School of Mathematical Sciences\\
  Shanghai Jiao Tong University\\
  Shanghai, China \\
  \texttt{zhengma@sjtu.edu.cn} \\
}

\makeatletter
\patchcmd{\@maketitle}{Anonymous \confName~submission}{\@author}{}{
  \PackageError{main}{Could not show authors in the review title}{Check the title definition in cvpr.sty.}
}
\makeatother

\begin{document}
\nolinenumbers
\maketitle
\begin{abstract}
Local image editing should realize a requested transformation while preserving unrelated source content. Flow-based editors provide effective semantic updates, yet these updates can also alter regions outside the intended edit. We propose PB-Flow, a training-free editor that estimates joint semantic support within a single editing trajectory and recurrently controls accumulated source-relative residuals. Each controlled state becomes the starting point for the next update, regulating both existing and newly proposed changes. Early source and target attention define fixed editing, uncertainty, and background regions. A closed-form proximal step implements spatial residual shrinkage with a step-dependent coefficient. Optional RGB compositing further restores source pixels outside the estimated support. We assess edit completion with model-assessed edit success rate, target-prompt alignment with CLIP-T, and background preservation with background LPIPS. On the FlowEdit benchmark with SD3 Medium and FLUX.1-dev, PB-Flow substantially improves background preservation over FlowEdit while maintaining competitive edit success and target alignment. Controlled studies support the complementary roles of spatial residual control, early joint support, and RGB preservation.
\end{abstract}

\section{Introduction}
\label{sec:introduction}
Local image editing aims to change selected semantic content while retaining the rest of a source image. A request such as replacing an animal, changing an object's material, or rewriting a sign should preserve unrelated textures, objects, and scene layout. Pretrained text-to-image models provide powerful semantic priors for these transformations, and training-free editors make them available without task-specific model updates~\cite{meng2022sdedit,kulikov2025flowedit}. However, target-prompt alignment alone does not specify which source details may change. Local editing therefore requires both a semantic transformation and an explicit mechanism for controlling its spatial extent.

Inversion-free flow editing provides a useful starting point for this task. FlowEdit~\cite{kulikov2025flowedit} directly transports a source image toward a target description using differences between source- and target-conditioned velocities. These updates act across the latent representation, allowing changes to accumulate outside the intended region. FlowAlign~\cite{kim2026flowalign} regularizes editing trajectories to improve source consistency, while SAM-Flow~\cite{cui2026sam} combines scout-based semantic localization with masked updates and source-anchored projection. These approaches motivate spatial control that preserves the requested transformation while suppressing unrelated changes.

Our objective is to realize the requested edit while preserving unrelated source content. We assess edit completion with model-assessed edit success rate (ESR), target-prompt alignment with CLIP-T, and background preservation with background LPIPS. Together, these measures describe how effectively an editor follows the requested transformation while retaining the surrounding scene.

We pursue this objective through recurrent spatial control of the accumulated source-relative residual. Preservation acts on the full change from the source, and the controlled state becomes the starting point for the next semantic update. This lets subsequent preservation regulate changes accumulated before support initialization as well as new proposals. Joint source and target evidence allocates editing freedom to the requested transformation, while stronger control outside this support retains the surrounding content.

PB-Flow implements this design within a single editing trajectory. During the first few steps, it aggregates source- and target-concept attention from the same model evaluations used for editing, then freezes the resulting support. Each subsequent differential-flow proposal is followed by spatial shrinkage of its full source-relative residual, and the controlled latent initializes the next update. A closed-form proximal formulation sets the shrinkage coefficient from the preservation field and integration step size. Optional RGB compositing, denoted RGBc, transfers source pixels outside the estimated support after decoding.

Experiments on the FlowEdit benchmark with SD3 Medium and FLUX.1-dev show that PB-Flow substantially improves background preservation over FlowEdit while maintaining competitive edit success and target alignment. PB-Flow matches FlowEdit's ESR on SD3 and exceeds SAM-Flow on both backbones. RGBc further improves preservation with little change in ESR or target alignment. Controlled studies connect preservation to spatial selectivity and residual recurrence, and examine how early joint evidence supports the requested transformation.

Our contributions are threefold:
\begin{itemize}
    \item We introduce spatial control of accumulated source-relative residuals in differential-flow editing. The controlled state initializes subsequent updates, allowing preservation to regulate both existing and newly proposed changes.
    \item We estimate joint source--target support during early editing and reuse it throughout the trajectory, avoiding a separate full-scout generation stage.
    \item We validate the resulting preservation benefits on two flow backbones and isolate the effects of state recurrence, localization evidence, and optional RGB compositing through controlled studies.
\end{itemize}

\section{Related work}
\label{sec:related-work}
\subsection{Training-free diffusion image editing}

Pretrained diffusion models support image editing through changes to sampling, conditioning, or image inversion. SDEdit~\cite{meng2022sdedit} adds noise to an input image and denoises it with a generative prior, using the noise level to balance input fidelity and synthesis freedom. Prompt-to-Prompt~\cite{hertz2023prompttoprompt} controls cross-attention to retain spatial structure during prompt changes. For real-image editing, Null-text Inversion~\cite{mokady2023nulltext} optimizes unconditional text embeddings around an inversion trajectory while keeping model weights fixed. These methods establish complementary ways to retain source information, but reconstruction or attention control does not by itself specify a spatial penalty on accumulated source-relative change. PB-Flow instead starts directly from the encoded source and applies an analytical preservation step during flow-based editing.

\subsection{Image editing with pretrained flow models}

Flow matching~\cite{lipman2023flow} and rectified flow~\cite{liu2023rectifiedflow} learn velocity fields for distribution transport, providing the foundation for flow-based image generation and editing. Scaling these models with joint image--text transformers enables high-resolution synthesis, as demonstrated by SD3~\cite{esser2024scaling}. Yang et al.~\cite{yang2025rectifiedprior} use pretrained rectified-flow models as plug-and-play priors and their iRFDS method optimizes noise for image inversion and subsequent editing. FlowEdit~\cite{kulikov2025flowedit} avoids explicit inversion by constructing a direct source-to-target editing ODE from paired velocity differences. FlowAlign~\cite{kim2026flowalign} introduces terminal source-similarity regularization through an optimal-control formulation to promote consistent trajectories. PB-Flow retains FlowEdit's semantic proposal and recurrently controls its full source-relative residual. Each controlled state initializes the next candidate update while a closed-form proximal step implements spatial preservation.

\subsection{Semantic localization and spatial preservation}

Spatially constrained editors combine localization with preservation outside the editing region. Blended Diffusion~\cite{avrahami2022blended} blends noised source content into the edited state using a supplied mask, while DiffEdit~\cite{couairon2023diffedit} estimates a mask from contrasting text-conditioned predictions for mask-guided generation. SAM-Flow~\cite{cui2026sam}, the closest spatial flow editor, combines source and full-scout attention with dynamic soft masks, temporal accumulation, and source-anchored projection. PB-Flow instead estimates joint support from early source and target editing branches, freezes the resulting preservation field, and applies continuous residual shrinkage, carrying each controlled state into the next update. This avoids a separate scout stage and ends attention readout after initialization. Final RGB compositing remains optional and is evaluated separately.

\section{Preliminaries}
\label{sec:preliminaries}
\subsection{Flow matching}
\label{sec:flow-matching}

We use a pretrained rectified-flow velocity field with $t=0$ denoting clean data and $t=1$ denoting noise. Editing follows decreasing time. We write $v^g$ for the guided velocity: SD3 uses classifier-free guidance~\cite{ho2022classifier}, while FLUX~\cite{blackforestlabs2024flux} uses embedded guidance. Appendix~\ref{app:backbone-details} specifies the guidance implementation.

\subsection{FlowEdit}
\label{sec:flowedit}

FlowEdit~\cite{kulikov2025flowedit} edits a source image using differences between source- and target-conditioned velocities, without first inverting the image to noise. Let $x_{\mathrm{src}}$ be the source latent, $c_{\mathrm{src}},c_{\mathrm{tar}}$ the source and target conditions, and $z(t)$ the editing state initialized as $z(1)=x_{\mathrm{src}}$. At time $t$, it constructs paired model inputs with shared noise:
\begin{equation}
    \begin{aligned}
        &u_t=(1-t)x_{\mathrm{src}}+t\epsilon,
        \qquad \epsilon\sim\mathcal{N}(0,I),\\
        &y_t=u_t+z(t)-x_{\mathrm{src}}.
    \end{aligned}
    \label{eq:flowedit-pair}
\end{equation}
The target input carries the accumulated edit since $y_t-u_t=z(t)-x_{\mathrm{src}}$. The editing dynamics are
\begin{equation}
    \frac{dz(t)}{dt}
    =\mathbb{E}_{\epsilon}\!\left[
    v^{g_{\mathrm{tar}}}(y_t,t,c_{\mathrm{tar}})-v^{g_{\mathrm{src}}}(u_t,t,c_{\mathrm{src}})\right],
    \label{eq:flowedit-ode}
\end{equation}
integrated toward $t=0$. In practice, sampled velocity differences approximate the expectation, and Euler integration discretizes the ODE over decreasing time steps $t_k$, with $z_k=z(t_k)$ and $k$ indexing iterations. Both full ($t_0=1$) and shortened ($t_0<1$) trajectories initialize at $z_0=x_{\mathrm{src}}$. PB-Flow uses the sampled differential flow to form semantic proposals and applies spatial proximal control to the accumulated residual.

\section{Our method}
\label{sec:method}

\begin{figure*}[t]
    \centering
    \begingroup
    \definecolor{flowblue}{HTML}{2875A7}
    \definecolor{floworange}{HTML}{CA7334}
    \definecolor{flowgray}{HTML}{64727D}
    \definecolor{flowborder}{HTML}{D8E0E6}
    \resizebox{\linewidth}{!}{%
    \begin{tikzpicture}[x=1cm,y=1cm,
        font=\sffamily\small,
        pic/.style={inner sep=0},
        tile/.style={inner sep=2pt,draw=flowborder,line width=.6pt,fill=white},
        heading/.style={font=\sffamily\bfseries\normalsize,rounded corners=4pt,
            minimum width=3.1cm,minimum height=.53cm,inner sep=3pt},
        edit/.style={draw=flowblue,line width=1.2pt,-{Stealth[length=2.5mm]}},
        guide/.style={draw=flowgray!75,line width=.8pt,-{Stealth[length=2mm]}},
        control/.style={draw=floworange,line width=1.2pt,-{Stealth[length=2.5mm]}}]
        \path[use as bounding box] (-.08,0) rectangle (20.65,6.65);
        \path[fill=flowblue!4,draw=flowborder,rounded corners=5pt,line width=.5pt]
            (2.83,.03) rectangle (6.97,1.99);
        \path[fill=flowgray!4,draw=flowborder,rounded corners=5pt,line width=.5pt]
            (14.60,.03) rectangle (17.84,1.99);
        \node[tile] (src) at (1.38,4.15) {\includegraphics[width=2.6cm,height=2.42cm]{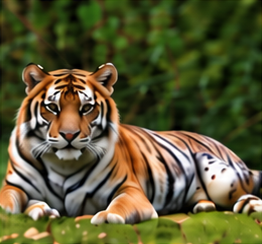}};
        \node[tile] (mid) at (7.22,4.15) {\includegraphics[width=2.6cm,height=2.42cm]{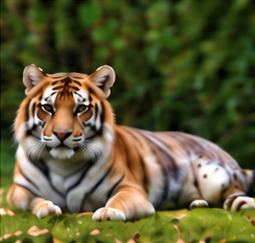}};
        \node[tile] (edited) at (12.88,4.15) {\includegraphics[width=2.6cm,height=2.42cm]{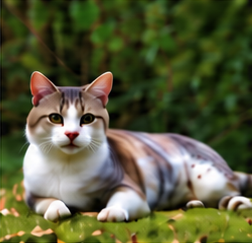}};
        \node[tile] (out) at (19.20,4.15) {\includegraphics[width=2.6cm,height=2.42cm]{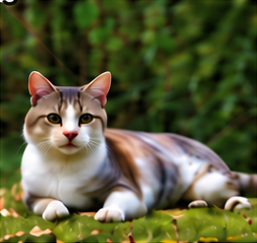}};
        \foreach \name/\label in {src/Source,mid/Intermediate,edited/Edited,out/Output}
            \node[anchor=north,font=\sffamily\bfseries\footnotesize] at (\name.south) [yshift=-4pt] {\label};
        \node[heading,text=flowblue,fill=flowblue!8] at (4.30,6.12) {Early steps};
        \node[anchor=south,font=\sffamily\bfseries\footnotesize,text=flowblue] at (4.30,4.43) {Edit};
        \node[heading,text=floworange,fill=floworange!10] at (10.05,6.12) {Later steps};
        \node[anchor=south,font=\sffamily\bfseries\footnotesize,text=flowblue] at (10.05,4.43) {Edit + control};
        \draw[flowborder,dashed,line width=.6pt] (8.88,2.5) -- (8.88,5.64);
        \draw[edit] (src.east) -- (mid.west);
        \foreach \x in {4.10,4.32} {
            \fill[flowblue] (\x,4.01) -- (\x+.13,4.15) -- (\x,4.29) -- cycle;
        }
        \draw[edit] (mid.east) -- (edited.west);
        \foreach \x in {9.68,10.35}
            \draw[floworange,line width=2.8pt,line cap=round] (\x,4.00) -- (\x,4.30);
        \node[pic] (asrc) at (3.50,1.20) {\includegraphics[width=1.05cm,height=1.10cm]{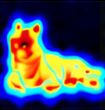}};
        \node[pic] at (4.62,1.20) {\includegraphics[width=1.05cm,height=1.10cm]{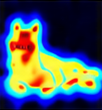}};
        \node[pic] (support) at (6.15,1.20) {\includegraphics[width=1.40cm,height=1.10cm]{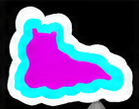}};
        \draw[guide] (4.30,3.77) -- (4.30,2.23);
        \node[font=\sffamily\bfseries\footnotesize,text=flowblue] at (4.90,.35) {Collect support};
        \draw[control,rounded corners=4pt] (support.north) -- (6.15,2.20) -- (10.02,2.20) -- (10.02,3.79);
        \node[font=\sffamily\footnotesize,text=floworange,anchor=south,fill=white,inner sep=2pt] at (8.40,1.72) {Fixed support};
        \draw[flowborder,dashed,line width=.6pt] (14.43,2.5) -- (14.43,5.64);
        \node[heading,text=flowgray,fill=flowgray!8] at (16.15,6.12) {Optional};
        \node[font=\sffamily\bfseries\footnotesize,text=flowgray] at (16.15,4.83) {Blend};
        \fill[flowgray!65] (16.15,4.15) circle[radius=.32];
        \fill[white] (15.924,3.924) arc[start angle=225,end angle=405,radius=.32] -- cycle;
        \draw[flowgray,line width=.8pt] (16.15,4.15) circle[radius=.32];
        \draw[flowgray,line width=.6pt] (15.924,3.924) -- (16.376,4.376);
        \draw[guide,dashed] (edited.east) -- (15.75,4.15);
        \draw[guide,dashed] (16.55,4.15) -- (out.west);
        \node[pic] (mask) at (15.35,1.20) {\includegraphics[width=1.25cm,height=1.10cm]{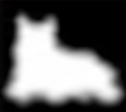}};
        \node[pic] (rgbsource) at (17.05,1.20) {\includegraphics[width=1.30cm,height=1.10cm]{\figuredir/figure1_source.png}};
        \node[anchor=north,font=\sffamily\footnotesize] at (mask.south) [yshift=-4pt] {Soft mask};
        \node[anchor=north,font=\sffamily\footnotesize] at (rgbsource.south) [yshift=-4pt] {Source};
        \draw[guide] (mask.north) -- (15.98,3.70);
        \draw[guide] (rgbsource.north) -- (16.36,3.70);
        \draw[guide] (support.east) -- (mask.west);
    \end{tikzpicture}%
    }
    \endgroup
    \caption{Overview of PB-Flow. Early FlowEdit steps collect joint semantic support without control. Once support is fixed, subsequent steps combine editing with support-guided proximal control. Optional RGB compositing uses a support-derived soft mask to blend the decoded edited image with the original source image, preserving source pixels outside the mask. Images and attention maps are schematic illustrations.}
    \label{fig:state-flow}
\end{figure*}

Given a source image, source and target descriptions, and their concept phrases, PB-Flow edits the image in a single trajectory (Figure~\ref{fig:state-flow}). We first encode the source and generate differential-flow proposals. During the first $w$ steps, we also collect source and target concept attention to construct a fixed preservation field. From the $w$-th step onward, each proposal undergoes spatial proximal control, and the controlled state initializes the next step. Finally, we decode the edited latent and optionally composite it with the source in RGB space.

\paragraph{Initialization.}
We encode the source image $I_{\mathrm{src}}$ with the pretrained variational autoencoder (VAE) and initialize the editing state:
\begin{equation}
    x_{\mathrm{src}}=a\bigl(\operatorname{mode}(E(I_{\mathrm{src}}))-b\bigr),
    \qquad z_0=x_{\mathrm{src}},
    \qquad r_0=0,
    \label{eq:encoding}
\end{equation}
where $E$ is the VAE encoder and $a,b$ are its latent scaling and shift parameters. At step $k$, we write the edited latent as $z_k=x_{\mathrm{src}}+r_k$, so $r_k$ tracks all accumulated changes relative to the fixed source. The backbone's text encoders map the source and target descriptions to $c_{\mathrm{src}}$ and $c_{\mathrm{tar}}$. We match their concept phrases to token positions for attention readout and an empty source or target concept set specifies addition or removal, respectively (more details in Appendix~\ref{app:concept-inputs}).

\paragraph{Semantic proposal.}
At each step, we use FlowEdit's paired velocity difference to propose a semantic update. For a decreasing schedule $t_0>\cdots>t_K=0$, let $h_k=t_k-t_{k+1}>0$. We sample fresh noise $\epsilon_k\sim\mathcal{N}(0,I)$ and form the source and target inputs with shared noise:
\begin{equation}
    u_k=(1-t_k)x_{\mathrm{src}}+t_k\epsilon_k,
    \qquad y_k=u_k+r_k.
    \label{eq:paired-inputs}
\end{equation}
The sampled velocity difference and Euler residual proposal are
\begin{align}
    \Delta v_k
        &=v^{g_{\mathrm{tar}}}(y_k,t_k,c_{\mathrm{tar}})-v^{g_{\mathrm{src}}}(u_k,t_k,c_{\mathrm{src}}),
        \label{eq:velocity-difference}\\
    \widetilde r_{k+1}
        &=r_k-h_k\Delta v_k.
        \label{eq:proposal}
\end{align}
This gives the candidate latent $\widetilde z_{k+1}=x_{\mathrm{src}}+\widetilde r_{k+1}$. During the first $w-1$ steps, we accept this proposal directly. The same model evaluations collect the attention used to initialize spatial control.

\paragraph{Early joint semantic support}
\label{sec:support}

During the first $w$ steps, we collect concept attention from the conditional source and target branches. Source concepts locate the content being transformed, while target concepts provide evidence for its intended appearance and newly introduced content. Combining them reserves space for both the original object and the requested transformation.

The source branch uses text-to-image attention. The target branch uses text-to-image attention when the concept sets share a phrase, and image-to-text attention otherwise. We quantile-normalize each map, average across selected layers and early steps, and smooth the result to obtain $F_{\mathrm{src}}$ and $F_{\mathrm{tar}}$ (Appendix~\ref{app:attention-details}). We then upsample both maps to the latent grid and take their pointwise maximum:
\begin{equation}
\begin{gathered}
    S_*=\Upsample(F_{\mathrm{src}}),
    \\
    T_*=\Upsample(F_{\mathrm{tar}}),
    \\
    U_*=\max(S_*,T_*),
\end{gathered}
\label{eq:joint-support}
\end{equation}
An empty concept set contributes zero evidence, so addition uses target evidence and removal uses source evidence. Immediately after the $w$-th forward, we initialize $U_*$ and construct the preservation field below for that step's proposal. We then freeze these fields and end attention readout, giving the remaining updates a consistent spatial reference. We use a fixed initialization window of $w$ steps for all tasks on both backbones. The defaults are specified in Appendix~\ref{app:repro-pb}.

\paragraph{Constructing the preservation field.}
We convert $U_*$ into an editing core $C$, an uncertainty band $Q$, and background $B$. These regions allow the intended edit, accommodate changing contours, and preserve surrounding content, respectively. Let $\mathcal{D}_r$ denote square max-pooling dilation with radius $r$ on the latent grid, and $\mathcal{A}_c$ spatial average pooling. Using support thresholds $\tau_{\mathrm{hi}},\tau_{\mathrm{lo}}$ and dilation radii $r_c,r_p$, we compute
\begin{align}
    C&=\mathcal{A}_c\!\left(\mathcal{D}_{r_c}\!\left(\mathbf{1}[U_*\geq\tau_{\mathrm{hi}}]\right)\right),\\
    P&=\max\!\left(\mathcal{D}_{r_p}\!\left(\mathbf{1}[U_*\geq\tau_{\mathrm{lo}}]\right),C\right),\\
    Q&=\clip(P-C,0,1),
    \qquad B=\clip(1-P,0,1).
    \label{eq:regions}
\end{align}
The continuous weights satisfy $C+Q+B=1$. We assign preservation strength to the band and background through
\begin{equation}
    \kappa=\lambda_{\mathrm{bg}}B+\lambda_{\mathrm{band}}Q.
    \label{eq:strength}
\end{equation}
where the field is broadcast across latent channels. Appendix~\ref{app:repro-support} gives the thresholds, morphology settings, and preservation strengths.

\paragraph{Controlling the accumulated residual.}
For each candidate residual $\widetilde r_{k+1}$, we apply spatial shrinkage using the source-preservation energy
\begin{equation}
    \Phi(r)=\frac12\sum_p\kappa(p)\|r(p)\|_2^2,
    \label{eq:energy}
\end{equation}
where $p$ indexes latent spatial locations and the norm spans channels. We balance fidelity to the candidate with source preservation through the proximal update
\begin{equation}
    r_{k+1}=\prox_{h_k\Phi}(\widetilde r_{k+1})
    =\argmin_r\left\{
    \frac12\|r-\widetilde r_{k+1}\|_2^2+h_k\Phi(r)\right\}.
    \label{eq:proximal-objective}
\end{equation}
The objective separates across positions and channels, yielding the closed-form update
\begin{equation}
    r_{k+1}=\frac{r_k-h_k\Delta v_k}{1+h_k\kappa},
    \qquad z_{k+1}=x_{\mathrm{src}}+r_{k+1}.
    \label{eq:closed-form}
\end{equation}
Division is elementwise, and this update is active from $k=w-1$ onward. We use $r_{k+1}$ in both the next paired velocity evaluation and the next residual proposal, completing the editing loop.

The retention factor $(1+h_k\kappa)^{-1}$ adapts preservation to the integration step size and local spatial strength. Applying it to the full candidate residual regulates both new changes and changes accumulated during earlier steps, while locations with $\kappa=0$ retain the proposal in full.

\paragraph{Optional RGB preservation}
\label{sec:rgb}

After the final editing step, we decode the latent to obtain
\begin{equation}
    \widehat I=D(z_K/a+b),
    \label{eq:decode}
\end{equation}
where $D$ is the VAE decoder. Optional RGB compositing (RGBc) restores source pixels outside the estimated editing region. We upsample the core-plus-band field $P$ to image resolution and apply inward feathering to obtain $\alpha_{\mathrm{RGB}}$ (Appendix~\ref{app:repro-rgb}), then blend
\begin{equation}
    I_o=\alpha_{\mathrm{RGB}}\widehat I
    +(1-\alpha_{\mathrm{RGB}})I_{\mathrm{src}}.
    \label{eq:compositing}
\end{equation}
We evaluate the decoded output $\widehat I$ and the composited output $I_o$ separately.

\section{Experiment}
\label{sec:experiment}
\subsection{Experimental setup}
\label{sec:experiment-setup}

\paragraph{Data and backbones.}
We use the FlowEdit benchmark~\cite{kulikov2025flowedit}, comprising 280 editing tasks from 77 source images, with the original source and target prompts. Experiments use pretrained SD3 Medium at $1024\times1024$ and FLUX.1-dev~\cite{blackforestlabs2024fluxweights} at $512\times512$, with different generation seeds across backbones to extend evaluation across backbone, resolution, and random initialization settings. Methods receive the same processed inputs and generation seed within each setting. Preprocessing and inference precision are described in Appendix~\ref{app:repro-protocol}.

\paragraph{Methods.}
We evaluate PB-Flow alongside FlowEdit, SAM-Flow, FlowAlign, SDEdit, and iRFDS. Each method follows its archived sampling, localization, and optimization recipe. PB-Flow and baseline configurations are detailed in Appendices~\ref{app:repro-pb} and~\ref{app:repro-baselines}.

\paragraph{Metrics.}
We measure edit completion with edit success rate (ESR), assessed through ten context-isolated evaluations by Codex-6.1 Sol. An output is counted as successful when at least seven evaluations judge that it satisfies the target description. We measure target-prompt alignment with CLIP-T and source-image similarity with CLIP-I, both computed from CLIP embeddings~\cite{radford2021learning}. Background preservation is evaluated with LPIPS~\cite{zhang2018unreasonable} outside independently annotated source-image rectangles. Full-image LPIPS, DINO feature similarity~\cite{caron2021emerging}, and DreamSim distance~\cite{fu2023dreamsim} provide complementary measures of source fidelity. We also report processing time, covering preprocessing, localization, editing, and decoding. Metric definitions, aggregation, and timing protocols are given in Appendices~\ref{app:repro-metrics}--\ref{app:repro-timing}.

\subsection{Main results}
\label{sec:experiment-main}

\begin{figure}[t]
    \centering
    \includegraphics[width=\linewidth]{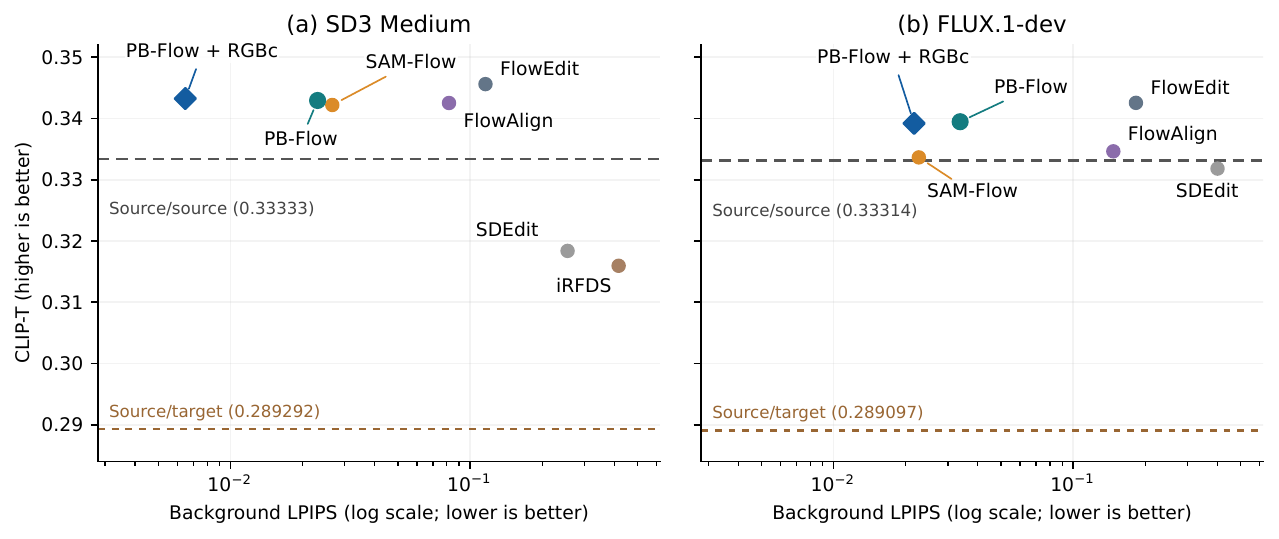}
    \caption{Target alignment versus background change on SD3 Medium (left) and FLUX.1-dev (right). The gray line shows mean source-image/source-prompt similarity as a contextual reference; the brown line shows the unedited source-image/target-prompt baseline.}
    \label{fig:tradeoff}
\end{figure}

We compare PB-Flow with FlowEdit, SAM-Flow, FlowAlign, and SDEdit on the full benchmark using both backbones, and additionally with iRFDS on SD3. Each method uses a fixed configuration across tasks, and PB-Flow is evaluated with and without RGBc. Table~\ref{tab:main} reports quality and processing time and Figure~\ref{fig:tradeoff} summarizes target alignment against background change, with source-image/source-prompt similarity and unedited target alignment as references. Figure~\ref{fig:qualitative} shows some editing examples and more examples in Appendix~\ref{app:qualitative-extra}.

\begin{table*}[t]
\centering
\caption{Editing results on SD3 Medium and FLUX.1-dev. ESR is the percentage of outputs judged successful. RGBc denotes RGB preservation and its rows include compositing time. Time is the mean processing time per task, measured in the same environment within each backbone setting using each method's native configuration (Appendix~\ref{app:repro-timing}).}
\label{tab:main}
\small\setlength{\tabcolsep}{4pt}
\begin{adjustbox}{max width=\linewidth}
\begin{tabular}{@{}llcccccccc@{}}
\toprule
Method & RGBc & ESR (\%) $\uparrow$ & CLIP-T $\uparrow$ & BG $\downarrow$ & LPIPS $\downarrow$ & CLIP-I $\uparrow$ & DINO $\uparrow$ & DreamSim $\downarrow$ & Time (s) $\downarrow$ \\
\midrule
\multicolumn{10}{l}{\textbf{SD3 Medium, $1024\times1024$}} \\
\cmidrule(lr){1-10}
FlowEdit & No & 88.21 & 0.34560 & 0.11594 & 0.21246 & 0.86669 & 0.72053 & 0.25031 & 22.07 \\
SAM-Flow & No & 85.00 & 0.34220 & 0.02662 & 0.12592 & 0.88746 & 0.75607 & 0.22050 & 168.50 \\
FlowAlign & No & 70.00 & 0.34252 & 0.08167 & 0.18526 & 0.83160 & 0.65444 & 0.31416 & 18.87 \\
SDEdit & No & 23.57 & 0.31839 & 0.25514 & 0.29650 & 0.91388 & 0.80495 & 0.14105 & 8.14 \\
iRFDS & No & 31.07 & 0.31595 & 0.41671 & 0.44461 & 0.80433 & 0.64406 & 0.31791 & 272.80 \\
\midrule
\rowcolor{blue!5}PB-Flow & No & 88.21 & 0.34293 & 0.02311 & 0.13263 & 0.87747 & 0.74222 & 0.24055 & 10.85 \\
\rowcolor{blue!5}PB-Flow & Yes & 88.21 & 0.34324 & 0.00649 & 0.12066 & 0.87858 & 0.74277 & 0.23940 & 10.86 \\
\midrule
\multicolumn{10}{l}{\textbf{FLUX.1-dev, $512\times512$}} \\
\cmidrule(lr){1-10}
FlowEdit & No & 67.86 & 0.34254 & 0.18266 & 0.26729 & 0.86389 & 0.72828 & 0.26425 & 9.17 \\
SAM-Flow & No & 49.64 & 0.33364 & 0.02269 & 0.10150 & 0.90610 & 0.81904 & 0.18593 & 243.82 \\
FlowAlign & No & 50.71 & 0.33463 & 0.14701 & 0.22741 & 0.88609 & 0.76239 & 0.22659 & 10.85 \\
SDEdit & No & 48.21 & 0.33182 & 0.40005 & 0.43167 & 0.85292 & 0.68188 & 0.27120 & 4.09 \\
\midrule
\rowcolor{blue!5}PB-Flow & No & 64.64 & 0.33947 & 0.03374 & 0.14545 & 0.88337 & 0.75862 & 0.24058 & 8.74 \\
\rowcolor{blue!5}PB-Flow & Yes & 63.93 & 0.33920 & 0.02168 & 0.13710 & 0.88455 & 0.75901 & 0.23950 & 8.74 \\
\bottomrule
\end{tabular}
\end{adjustbox}
\end{table*}

\begin{figure*}[t]
\centering
\begingroup
\setlength{\tabcolsep}{2pt}
\setlength{\panelwidth}{.117\linewidth}
\begin{adjustbox}{max width=\linewidth}
\begin{tabular}{@{}cccccccc@{}}
 & \multicolumn{7}{c}{\small SD3 Medium} \\[2pt]
\scriptsize Source image & \scriptsize FlowEdit & \scriptsize SAM-Flow & \scriptsize FlowAlign & \scriptsize SDEdit & \scriptsize iRFDS & \scriptsize PB-Flow & \scriptsize PB + RGBc \\[3pt]
\includegraphics[width=\panelwidth]{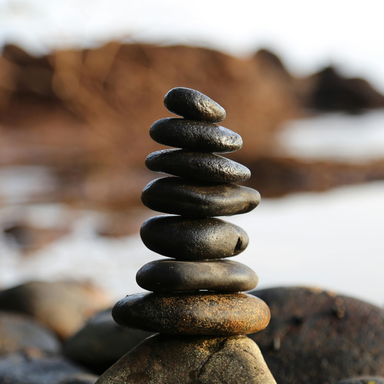} & \includegraphics[width=\panelwidth]{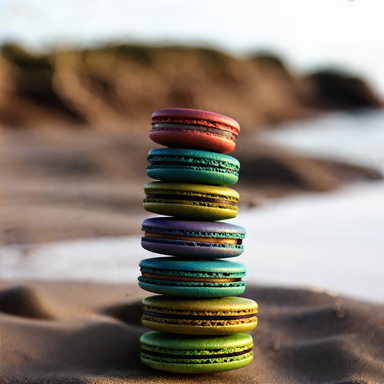} & \includegraphics[width=\panelwidth]{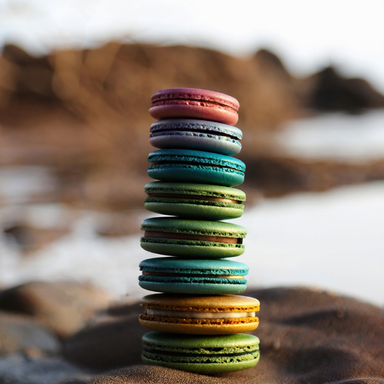} & \includegraphics[width=\panelwidth]{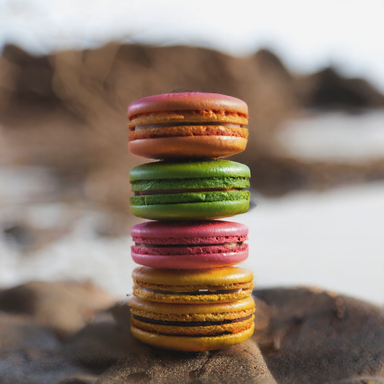} & \includegraphics[width=\panelwidth]{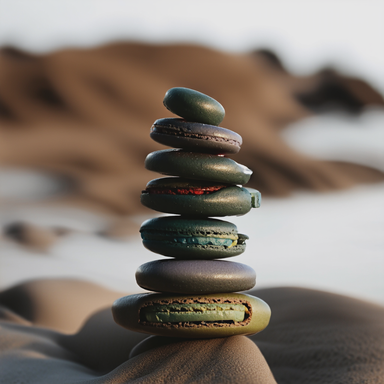} & \includegraphics[width=\panelwidth]{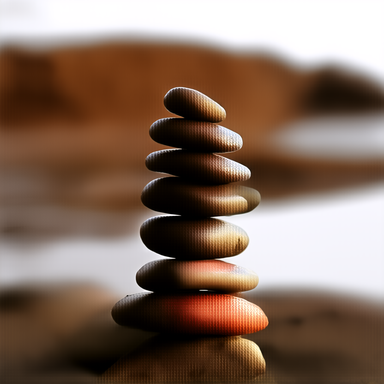} & \includegraphics[width=\panelwidth]{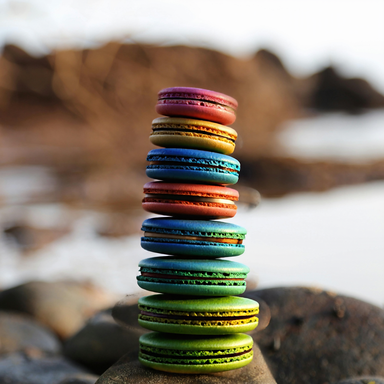} & \includegraphics[width=\panelwidth]{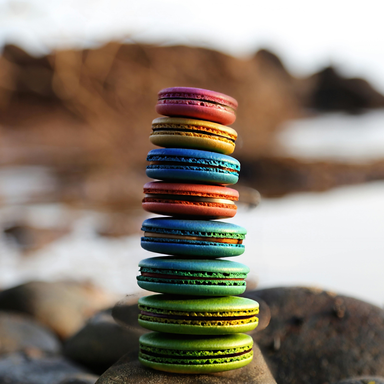} \\[1pt]
 & \includegraphics[width=\panelwidth]{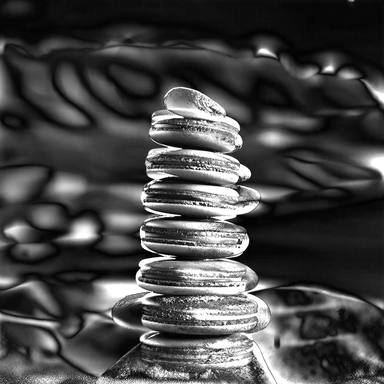} & \includegraphics[width=\panelwidth]{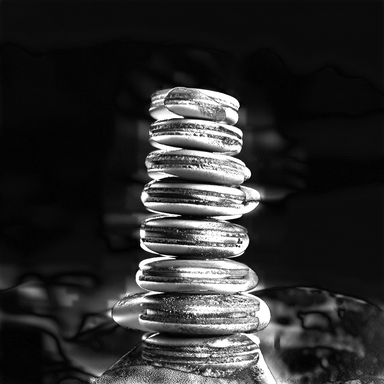} & \includegraphics[width=\panelwidth]{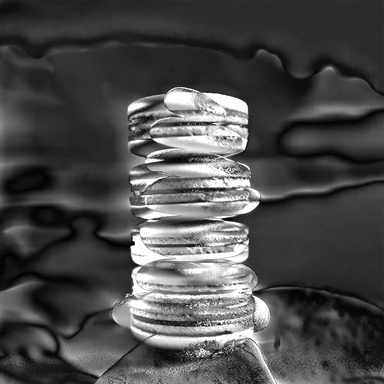} & \includegraphics[width=\panelwidth]{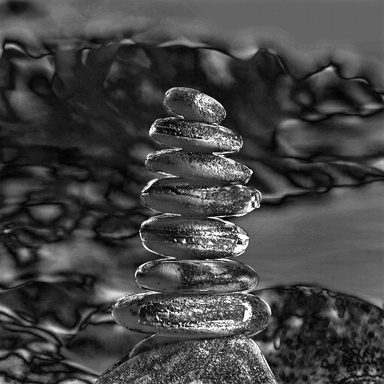} & \includegraphics[width=\panelwidth]{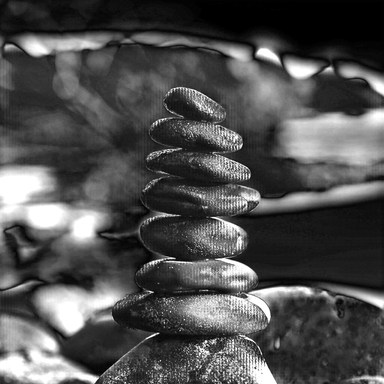} & \includegraphics[width=\panelwidth]{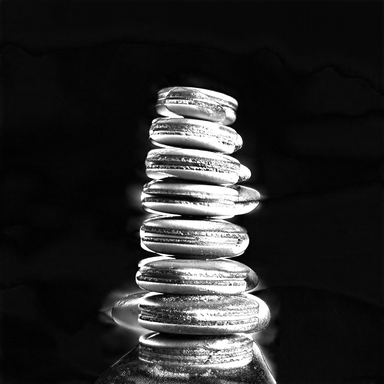} & \includegraphics[width=\panelwidth]{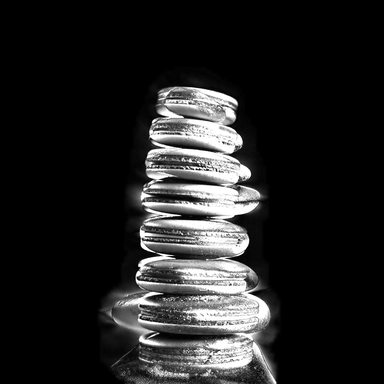} \\[2pt]
\multicolumn{8}{c}{\scriptsize\itshape A stack of \textcolor{red}{gray rocks} on a beach\quad$\rightarrow$\quad A stack of \textcolor{green!55!black}{colorful macarons} on a beach} \\[7pt]
\includegraphics[width=\panelwidth]{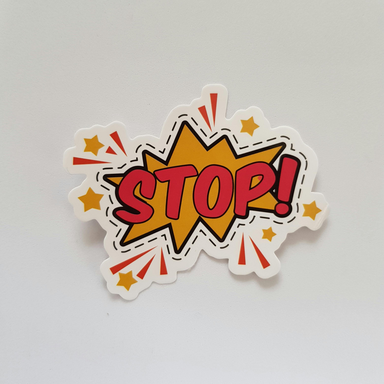} & \includegraphics[width=\panelwidth]{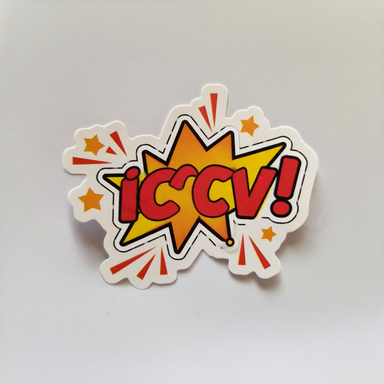} & \includegraphics[width=\panelwidth]{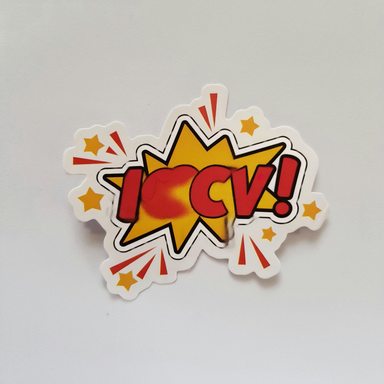} & \includegraphics[width=\panelwidth]{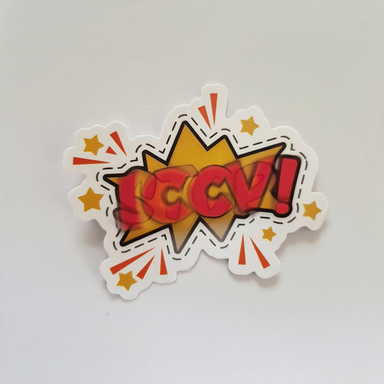} & \includegraphics[width=\panelwidth]{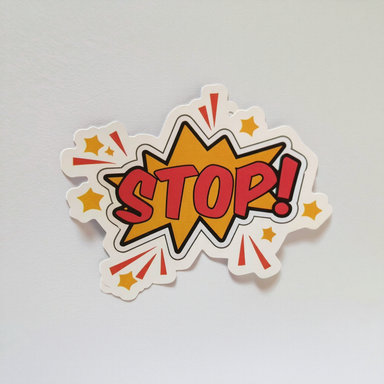} & \includegraphics[width=\panelwidth]{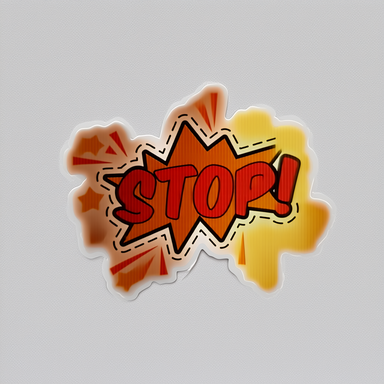} & \includegraphics[width=\panelwidth]{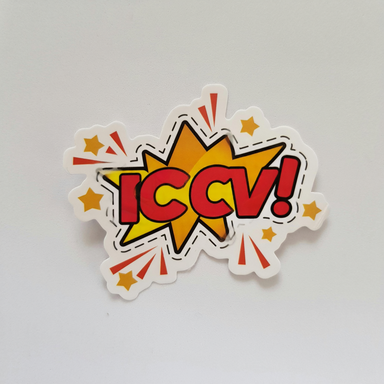} & \includegraphics[width=\panelwidth]{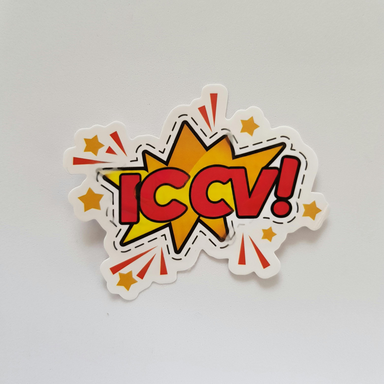} \\[1pt]
 & \includegraphics[width=\panelwidth]{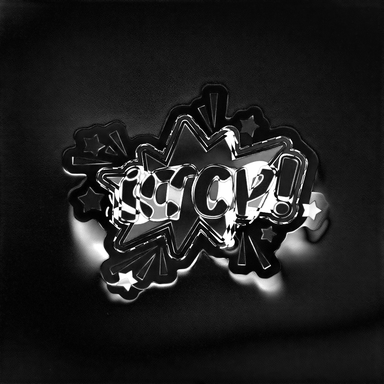} & \includegraphics[width=\panelwidth]{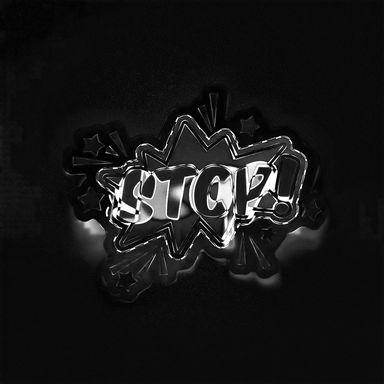} & \includegraphics[width=\panelwidth]{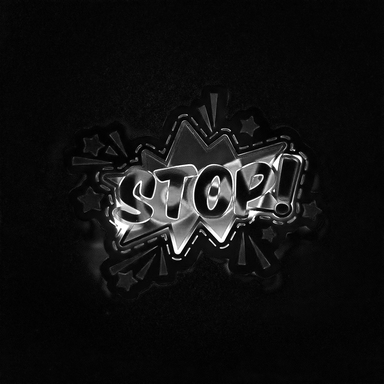} & \includegraphics[width=\panelwidth]{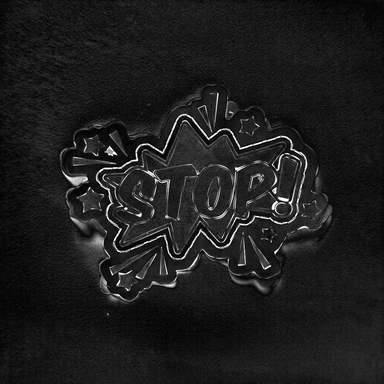} & \includegraphics[width=\panelwidth]{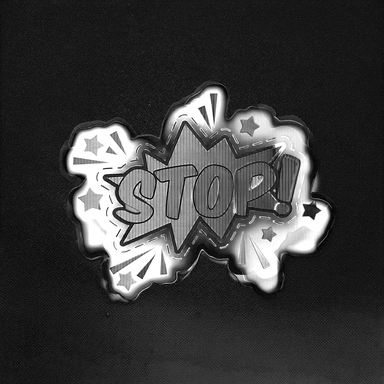} & \includegraphics[width=\panelwidth]{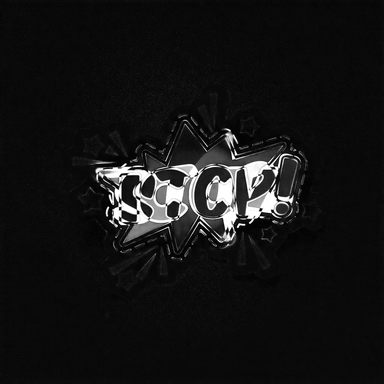} & \includegraphics[width=\panelwidth]{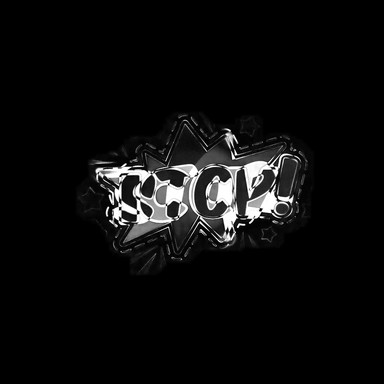} \\[2pt]
\multicolumn{8}{c}{\scriptsize\itshape A \textcolor{red}{STOP!} sticker in red and yellow\quad$\rightarrow$\quad An \textcolor{green!55!black}{ICCV!} sticker in red and yellow} \\[7pt]
\end{tabular}
\end{adjustbox}
\endgroup
\caption{Editing examples on SD3 Medium. Each example shows edited images and source-relative pixel differences on a shared display scale. Red and green highlight source and target concepts in shortened prompts. Additional edit types appear in Appendix~\ref{app:qualitative-extra}.}
\label{fig:qualitative}
\end{figure*}

PB-Flow substantially improves background preservation over FlowEdit while maintaining competitive edit success and target alignment. On SD3, it matches FlowEdit's ESR and achieves lower background LPIPS than the evaluated raw baselines. On FLUX, raw PB-Flow achieves near-minimal background LPIPS while retaining an ESR close to FlowEdit and substantially higher than SAM-Flow. RGBc improves preservation with little change in ESR or alignment, bringing FLUX background LPIPS slightly below that of SAM-Flow. The examples show changes concentrated around edited content, with further SD3 and FLUX examples in Appendix~\ref{app:qualitative-extra}. PB-Flow also processes images faster than FlowEdit, SAM-Flow, and FlowAlign, with a small additional cost for RGBc.

\subsection{Ablation studies}
\label{sec:experiment-ablation}

All ablations use SD3 Medium with the same resolution and generation seed as the main SD3 experiment. We examine state recurrence, the controlled quantity, localization evidence, and the contribution of RGBc.

\subsubsection{State recurrence}
\label{sec:ablation-spatial}

We compare a dual-state variant inspired by SAM-Flow~\cite{cui2026sam} with PB-Flow's projected-state recurrence, using the same frozen support, semantic proposal settings, noise, control onset, and query budget. Both use the step-dependent coefficient $\eta_k=(1+h_k\kappa)^{-1}$ and query the model with the projected state $z_k$. The dual-state variant accumulates updates in a separate state $\bar z_k$, while PB-Flow starts each candidate from $z_k$. Their updates are given below, with $\delta_k$ denoting the semantic increment. Table~\ref{tab:anchoring} compares their raw outputs. Appendix~\ref{app:recurrence} reports the complete comparison of recurrence and coefficient rules.

\begin{align*}
\text{Dual state:}\quad
\bar z_{k+1}&=\bar z_k+\delta_k,\\
z_{k+1}&=x_{\mathrm{src}}+\eta_k\odot(\bar z_{k+1}-x_{\mathrm{src}}),\\
\text{Projected recurrence:}\quad
\widetilde z_{k+1}&=z_k+\delta_k,\\
z_{k+1}&=x_{\mathrm{src}}+\eta_k\odot(\widetilde z_{k+1}-x_{\mathrm{src}}).
\end{align*}

\begin{table*}[t]
\centering
\caption{Effect of state recurrence on editing quality and background preservation. Both variants are evaluated without RGB compositing.}
\label{tab:anchoring}
\small\setlength{\tabcolsep}{3pt}
\begin{adjustbox}{max width=\linewidth}
\begin{tabular}{@{}llcccccc@{}}
\toprule
Variant & Recurrence & CLIP-T $\uparrow$ & BG LPIPS $\downarrow$ & LPIPS $\downarrow$ & CLIP-I $\uparrow$ & DINO $\uparrow$ & DreamSim $\downarrow$ \\
\midrule
Dual-state anchor & Unprojected & 0.34805 & 0.09802 & 0.21790 & 0.85830 & 0.70113 & 0.27206 \\
\rowcolor{gray!10} Recurrent anchor (PB) & Projected & 0.34293 & 0.02311 & 0.13263 & 0.87747 & 0.74222 & 0.24055 \\
\bottomrule
\end{tabular}
\end{adjustbox}
\end{table*}

Recurrent anchoring yields stronger background preservation with a modest decrease in CLIP-T. We therefore adopt this recurrence to prioritize background retention while maintaining competitive target alignment.

\subsubsection{Accumulated residuals versus increment control}
\label{sec:ablation-control}

\begin{figure}[t]
    \centering
    \includegraphics[width=\linewidth]{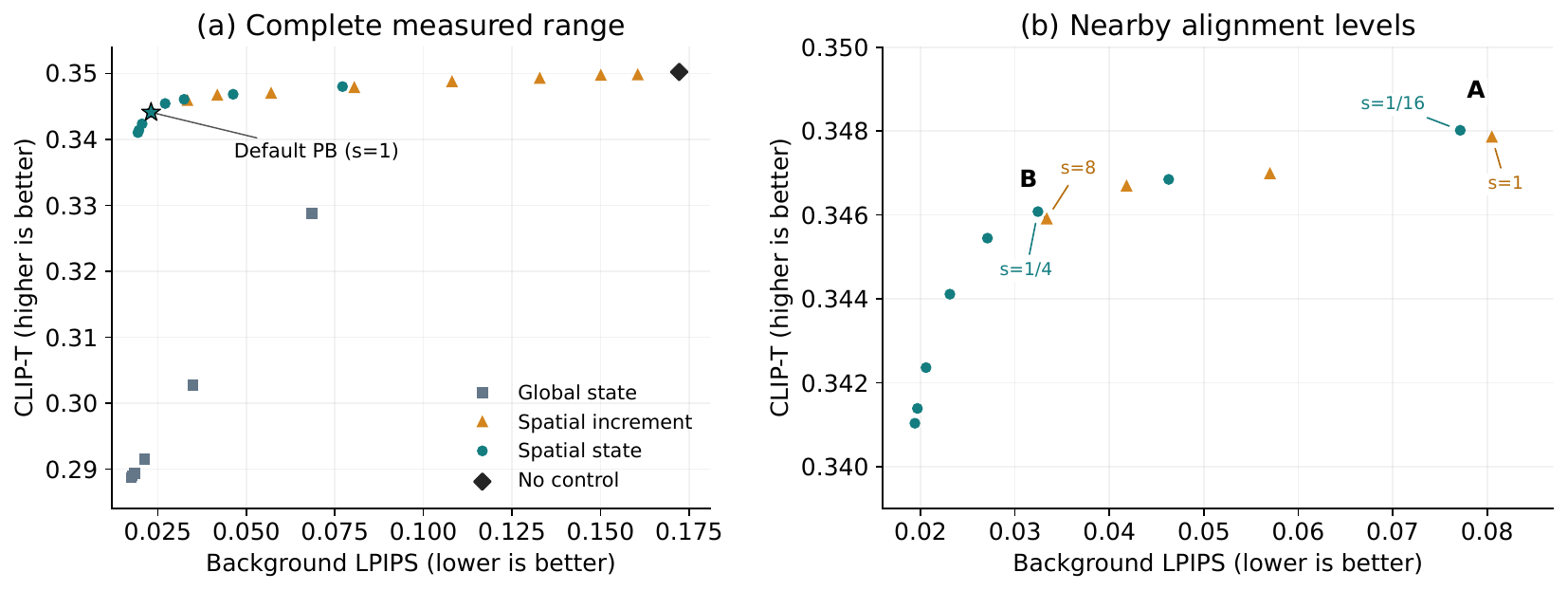}
    \caption{Background preservation across control strengths. The overall view shows all completed configurations, while the enlarged view highlights nearby alignment levels for spatial state and increment control. A and B mark archived cross-strength comparisons (Appendix~\ref{app:control-sweep}) and the star denotes default PB-Flow. 
    }
    \label{fig:control-alignment}
\end{figure}

We sweep preservation strength $s$ for global accumulated-residual control, spatial increment control, and spatial accumulated-residual control. All variants share guidance, noise, and control onset and the spatial variants also share frozen support. The updates below use the semantic increment $\delta_k=\widetilde z_{k+1}-z_k$ and default spatial field $\kappa$. Increment control scales the new update, while accumulated-residual control also scales changes carried from earlier steps. Figure~\ref{fig:control-alignment} compares alignment and preservation on the common background-valid tasks, with the complete sweep in Appendix~\ref{app:control-sweep}.

\begin{align}
    z_{k+1}^{\mathrm{none}}&=z_k+\delta_k,\\
    z_{k+1}^{\mathrm{global}}&=x_{\mathrm{src}}+\frac{z_k+\delta_k-x_{\mathrm{src}}}{1+24h_ks},\\
    z_{k+1}^{\mathrm{increment}}&=z_k+\frac{\delta_k}{1+h_ks\kappa},\\
    z_{k+1}^{\mathrm{state}}&=x_{\mathrm{src}}+\frac{z_k+\delta_k-x_{\mathrm{src}}}{1+h_ks\kappa}.
\end{align}

Among the three control strategies, our accumulated-residual control achieves the strongest background preservation while maintaining competitive target alignment. In the nearby-alignment comparisons A and B, it yields lower background LPIPS together with slightly higher CLIP-T than increment control. These results support controlling the full accumulated residual to improve the balance between target alignment and background preservation.

\subsubsection{Joint support from the editing trajectory}
\label{sec:ablation-evidence}

We test the contributions of source and target evidence and compare early joint localization with full-scout localization. Source-only, target-only, and joint evidence are evaluated on tasks containing both concept sets, while the scout comparison uses the full task set. All variants share support construction, accumulated-residual control, and activation windows, with RGBc disabled. Full-scout localization replaces early target evidence with attention from a complete FlowEdit-generated image. Table~\ref{tab:support} reports quality and total processing time, and Figure~\ref{fig:localization-joint} visualizes the evidence, control regions, and outputs.

\begin{table}[t]
\centering
\caption{Localization evidence with the same downstream editing configuration, state control, support construction, and activation window. All outputs are raw. Time is the mean processing time per task for each displayed task set. Full-scout time includes scout preparation and downstream editing.}
\label{tab:support}
\small\setlength{\tabcolsep}{4pt}
\begin{adjustbox}{max width=\linewidth}
\begin{tabular}{@{}lrrrr@{}}
\toprule
Evidence & CLIP-T $\uparrow$ & BG LPIPS $\downarrow$ & LPIPS $\downarrow$ & Time (s) $\downarrow$ \\
\midrule
\multicolumn{5}{l}{Both concepts present} \\
Source only & 0.33920 & 0.02060 & 0.11504 & 10.95 \\
Target only & 0.34211 & 0.02200 & 0.12621 & 11.25 \\
Early source + target & 0.34261 & 0.02290 & 0.13334 & 10.85 \\
\midrule
\multicolumn{5}{l}{Full task set} \\
Early source + target & 0.34293 & 0.02311 & 0.13263 & 10.85 \\
Early source + full scout & 0.34309 & 0.02348 & 0.13320 & 24.81 \\
\bottomrule
\end{tabular}
\end{adjustbox}
\end{table}

\begin{figure*}[t]
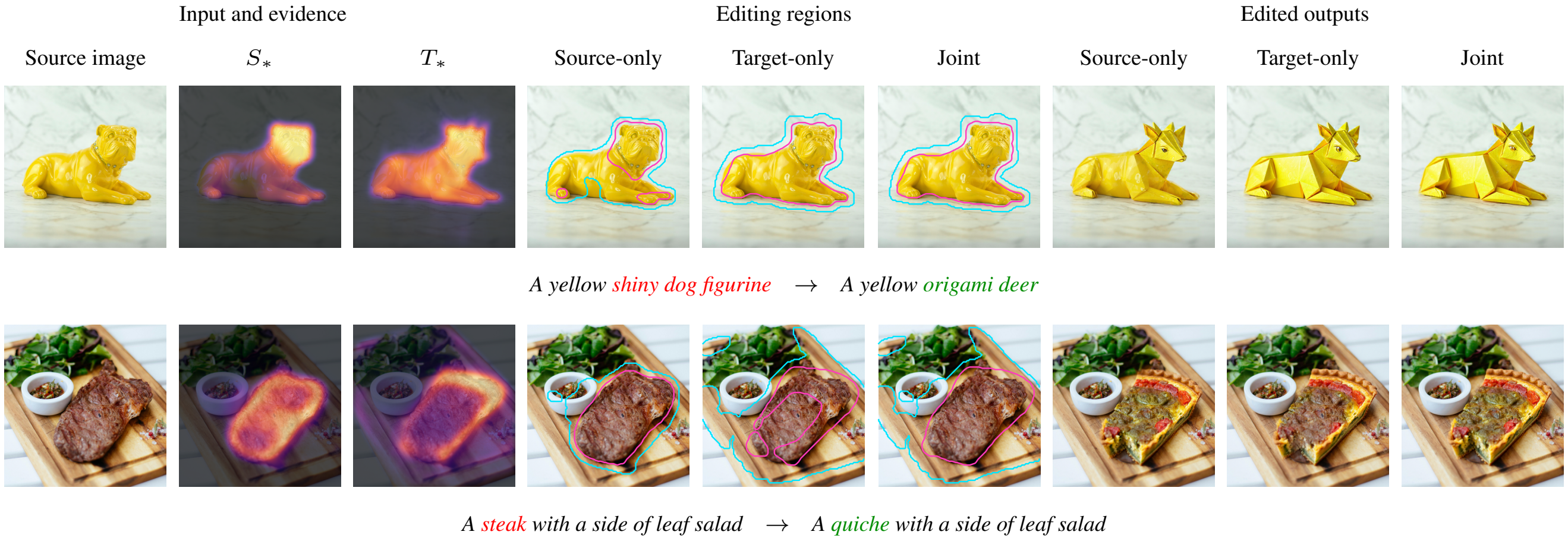

    \centering
    \begingroup
\setlength{\tabcolsep}{2pt}
\setlength{\panelwidth}{.103\linewidth}
\begin{adjustbox}{max width=\linewidth}
\begin{tabular}{@{}ccccccccc@{}}
\multicolumn{3}{c}{\scriptsize Input and evidence} & \multicolumn{3}{c}{\scriptsize Editing regions} & \multicolumn{3}{c}{\scriptsize Edited outputs} \\[2pt]
\scriptsize Source image & \scriptsize $S_*$ & \scriptsize $T_*$ & \scriptsize Source-only & \scriptsize Target-only & \scriptsize Joint & \scriptsize Source-only & \scriptsize Target-only & \scriptsize Joint \\
\end{tabular}
\end{adjustbox}
\endgroup
    \caption{Complementary source and target support. The source-only editing core incompletely covers the torso in the top row and the target-only core covers only part of the steak in the bottom row. Joint support covers these complementary regions. Heatmaps show $S_*,T_*$ on a common $[0,1]$ scale. Magenta and cyan contours mark the half-level boundaries of the editing core $C$ and core-plus-band field $P$.}
    \label{fig:localization-joint}
\end{figure*}

Together, Table~\ref{tab:support} and Figure~\ref{fig:localization-joint} show that joint support better covers the regions involved in the requested transformation, enabling more complete edits while maintaining comparable background preservation. Early joint evidence also achieves alignment and preservation close to full-scout localization at substantially lower processing cost. Additional addition and scout comparisons appear in Appendix~\ref{app:localization-diagnostics}.

\subsubsection{Spatial selectivity and complementary RGB preservation}

We compare unconstrained editing, global accumulated-residual control, spatial accumulated-residual control, and RGBc applied to unconstrained or spatially controlled outputs (Table~\ref{tab:components}). All variants share semantic proposal settings, and global and spatial control use the same onset. The spatial and composited variants share early joint support and both RGBc variants use identical blending weights, allowing us to examine the contributions of trajectory control and final pixel transfer.

\begin{table}[t]
\centering
\caption{Ablation study on spatial control and RGB preservation. All variants share semantic proposal parameters. Global control uses the default background strength (Appendix~\ref{app:repro-variants}), and global and spatial control start at the same iteration. C and E use the same compositing weights.}
\label{tab:components}
\small\setlength{\tabcolsep}{4pt}
\begin{adjustbox}{max width=\linewidth}
\begin{tabular}{@{}llllrrr@{}}
\toprule
ID & Support & Control & RGBc & CLIP-T $\uparrow$ & BG LPIPS $\downarrow$ & LPIPS $\downarrow$ \\
\midrule
A & -- & None & No & 0.34905 & 0.17221 & 0.27337 \\
B & -- & Global state & No & 0.28899 & 0.01777 & 0.01986 \\
C & Early joint & None & Yes & 0.34646 & 0.01914 & 0.16571 \\
D & Early joint & Spatial state & No & 0.34293 & 0.02311 & 0.13263 \\
E & Early joint & Spatial state & Yes & 0.34324 & 0.00649 & 0.12066 \\
\bottomrule
\end{tabular}
\end{adjustbox}
\end{table}

Spatial control retains substantially more target alignment than global control while reducing background change relative to unconstrained editing. RGBc improves preservation for both unconstrained and controlled outputs. With identical compositing weights, spatially controlled outputs retain a further preservation benefit, showing that trajectory control and final RGB compositing contribute complementary gains.

\subsection{Support robustness}
\label{sec:experiment-robust}

We vary the early attention-collection window and compare fixed support with periodic online updates on the full benchmark. All variants use the same accumulated-residual control with RGBc disabled. Table~\ref{tab:robust} reports alignment and background preservation; Appendix~\ref{app:support-robustness} describes the refresh protocol.

\begin{table}[t]
\centering
\caption{Support robustness on SD3 Medium with RGBc disabled. Frozen support uses initialization window $w$, while online support is initialized at $w=6$ and periodically refreshed. The shaded row marks the default.}
\label{tab:robust}
\small\setlength{\tabcolsep}{8pt}
\begin{adjustbox}{max width=\linewidth}
\begin{tabular}{@{}lcrr@{}}
\toprule
Support & Window $w$ & CLIP-T $\uparrow$ & BG LPIPS $\downarrow$ \\
\midrule
Frozen & 2 & 0.34249 & 0.02319 \\
Frozen & 4 & 0.34257 & 0.02311 \\
\rowcolor{gray!10} Frozen (default) & 6 & 0.34293 & 0.02311 \\
Frozen & 8 & 0.34279 & 0.02317 \\
Online & 6 & 0.34352 & 0.02544 \\
\bottomrule
\end{tabular}
\end{adjustbox}
\end{table}

PB-Flow is robust to the attention-collection window $w$, with closely grouped alignment and preservation scores across the tested settings. Frozen and online support offer comparable overall performance with different trade-offs: online refresh slightly favors target alignment, while freezing favors background preservation. We therefore adopt frozen support for its simplicity and effectiveness.

\section{Conclusion}
\label{sec:conclusion}
We presented PB-Flow, which estimates early joint semantic support within a single editing trajectory and recurrently controls accumulated source-relative residuals. The controlled state initializes each subsequent update, sustaining preservation throughout editing. Across two flow backbones, PB-Flow substantially improves background preservation over FlowEdit while maintaining competitive edit success and target alignment. Controlled studies support the roles of residual recurrence and early joint evidence, with optional RGB compositing providing additional preservation.

\section*{LLM Usage Statement}

We used ChatGPT to assist with code implementation, the organization and visualization of experimental results, and language editing and formatting of the manuscript. We also used Codex-6.1 Sol to assess edit success rate. We reviewed and verified the resulting code, analyses, visualizations, and text, and take full responsibility for the evaluation protocol, reported results, and submitted work.

{
    \small
    \bibliographystyle{ieeenat_fullname}
    \bibliography{references}
}

\clearpage
\setcounter{figure}{0}
\setcounter{table}{0}
\setcounter{equation}{0}
\renewcommand{\thefigure}{S\arabic{figure}}
\renewcommand{\thetable}{S\arabic{table}}
\renewcommand{\theequation}{S\arabic{equation}}
\renewcommand{\theHfigure}{S\arabic{figure}}
\renewcommand{\theHtable}{S\arabic{table}}
\renewcommand{\theHequation}{S\arabic{equation}}
\providecommand{\paperlabelprefix}{}
\appendix
\makeatletter
\setlength{\@dblfptop}{0pt}
\setlength{\@dblfpsep}{12pt}
\setlength{\@dblfpbot}{0pt plus 1fil}
\makeatother
\section{Additional method details}
\label{app:method-details}

We detail the concept inputs, attention readout, backbone implementation, and RGB compositing used by PB-Flow. Numerical defaults are collected in Appendix~\ref{app:repro-pb}.

\subsection{Concept inputs}
\label{app:concept-inputs}

Concept phrases are prepared before generation and stored in each task record, with the same inputs supplied to PB-Flow and SAM-Flow. The preparation script uses source-object annotations and prompt-grounded target terms, retains shared object nouns for attribute and material edits, and applies explicit task-level phrase overrides. Phrase matching is case-insensitive and respects word boundaries. Addition tasks have empty source concepts and specified target concepts.

\subsection{Concept attention and evidence aggregation}
\label{app:attention-details}

\paragraph{Concept attention.}
We extract concept evidence from the conditional source and target branches of the model's joint image--text attention. Let $\beta\in\{\mathrm{src},\mathrm{tar}\}$ index the branch, $k$ the editing step, $\ell$ the transformer layer, and $h\in\{1,\ldots,H\}$ the attention head. The full joint attention matrix has entries
\begin{equation}
    A^{\beta,k,\ell,h}_{ij}
    =\frac{\exp(q_i^\top k_j/\sqrt{d})}
    {\sum_{m\in\mathcal{I}\cup\mathcal{T}}
    \exp(q_i^\top k_m/\sqrt{d})},
    \label{eq:joint-attention}
\end{equation}
where $i$ indexes query tokens, $j$ indexes key tokens, $d$ is the head dimension, and $\mathcal{I},\mathcal{T}$ are the image and text token index sets. Attention readout preserves the transformer's original attention output.

Let $\mathcal{C}_\beta\subseteq\mathcal{T}$ contain the text token positions of the selected concepts in branch $\beta$, and let $i(p)\in\mathcal{I}$ be the image token at spatial grid position $p$. We reduce the joint attention matrix to a concept-attention map by either of two readouts:
\begin{align}
    M^{\mathrm{T2I}}_{\beta,k,\ell}(p)
    &=\frac{1}{H|\mathcal{C}_\beta|}
      \sum_{h=1}^{H}\sum_{j\in\mathcal{C}_\beta}
      A^{\beta,k,\ell,h}_{j,i(p)},
      \label{eq:concept-t2i}\\
    M^{\mathrm{I2T}}_{\beta,k,\ell}(p)
    &=\frac{1}{H}\sum_{h=1}^{H}
      \sum_{j\in\mathcal{C}_\beta}\alpha_{\beta,j}
      A^{\beta,k,\ell,h}_{i(p),j},
      \label{eq:concept-i2t}
\end{align}
where $\alpha_{\beta,j}\geq0$ are concept-token aggregation weights satisfying $\sum_{j\in\mathcal{C}_\beta}\alpha_{\beta,j}=1$. In the text-to-image (T2I) readout, concept text tokens are queries and image tokens are keys; in the image-to-text (I2T) readout, their roles are reversed. Both maps lie on the image-token grid.

We denote the selected readout by $M_{\beta,k,\ell}$. The source branch uses $M^{\mathrm{T2I}}_{\mathrm{src},k,\ell}$. The target branch uses $M^{\mathrm{T2I}}_{\mathrm{tar},k,\ell}$ when the source and target concept sets share a case-insensitive complete phrase, and $M^{\mathrm{I2T}}_{\mathrm{tar},k,\ell}$ otherwise. This choice uses shared concept queries to localize existing content, and image queries to identify locations associated with different target concepts.

\paragraph{Aggregation and initialization.}
We quantile-normalize each step--layer map over its spatial positions before aggregation:
\begin{equation}
    \overline M_{\beta,k,\ell}(p)
    =\clip\!\left(
    \frac{M_{\beta,k,\ell}(p)-Q_{q_{\mathrm{lo}}}(M_{\beta,k,\ell})}
    {Q_{q_{\mathrm{hi}}}(M_{\beta,k,\ell})-Q_{q_{\mathrm{lo}}}(M_{\beta,k,\ell})},0,1\right),
    \label{eq:normalization}
\end{equation}
where $Q_q(M)$ is the $q$-quantile of the values in map $M$, and $q_{\mathrm{lo}},q_{\mathrm{hi}}$ specify the normalization range. We set $\overline M_{\beta,k,\ell}=0$ when this range is below a tolerance $\varepsilon_{\mathrm{norm}}$. Averaging over the first $w$ steps and the branch-specific selected layers $\mathcal{L}_\beta$, followed by spatial smoothing $\mathcal{A}_s$, gives the token-grid evidence
\begin{equation}
    F_\beta=\mathcal{A}_s\!\left(
    \frac{1}{w|\mathcal{L}_\beta|}
    \sum_{k=0}^{w-1}\sum_{\ell\in\mathcal{L}_\beta}
    \overline M_{\beta,k,\ell}\right).
    \label{eq:branch-evidence}
\end{equation}

\subsection{Backbone implementation}
\label{app:backbone-details}

SD3 uses the classifier-free guided velocity
\begin{equation}
    v^{g}(x,t,c)=v_\theta(x,t,\varnothing)
    +g\bigl[v_\theta(x,t,c)-v_\theta(x,t,\varnothing)\bigr],
    \label{eq:cfg}
\end{equation}
where $g$ is the guidance scale and $\varnothing$ is the empty text condition. FLUX uses its native embedded guidance.

For SD3, the VAE latent grid is $128\times128$ and the image-token grid is $64\times64$. The two CLIP encoders use sequence length 77 and T5 uses 256. I2T aggregation assigns weights 1 and 0.3 to selected CLIP and T5 positions, respectively, then normalizes over selected positions. T2I readout averages concept tokens and heads. The source and target conditional and unconditional entries are batched into one transformer call per editing step, using empty negative prompts. FLUX reads concept attention from T5 positions with sequence length 512 in double-stream (D) and single-stream (S) blocks. Source evidence uses S13, and target evidence equally averages D18 and S31, with zero-based block indices. FLUX predicts source and target velocities in separate calls.

\subsection{RGB mask and feathering}
\label{app:repro-rgb}

RGBc uses the core-plus-band field $P$ for all task types. We upsample $P$ to image resolution, threshold it, and apply square pixel dilation:
\begin{equation}
\begin{gathered}
    M_{\mathrm{RGB}}=\mathcal{D}^{\mathrm{pix}}_\rho
    \left(\mathbf{1}[\Upsample(P)>\tau_{\mathrm{RGB}}]\right),
    \\
    \rho=\max(1,\operatorname{round}(W/128)),
\end{gathered}
\label{eq:rgb-mask}
\end{equation}
where $W$ is image width. Inward feathering averages square erosions of this mask:
\begin{equation}
    \alpha_{\mathrm{RGB}}=\frac{1}{\rho}\sum_{r=0}^{\rho-1}
    \mathcal{E}^{\mathrm{pix}}_r(M_{\mathrm{RGB}}),
    \qquad \mathcal{E}^{\mathrm{pix}}_0(M_{\mathrm{RGB}})=M_{\mathrm{RGB}}.
    \label{eq:feathering}
\end{equation}
The same weight blends all RGB channels in Equation~\eqref{\paperlabelprefix eq:compositing}. The output is rounded, clipped to $[0,255]$, and stored as uint8. Table~\ref{tab:repro-pb} lists the threshold and resulting pixel radii.

\begin{table*}[t]
\centering
\caption{PB-Flow defaults across all tasks. Layer and block indices follow the archived implementation.}
\label{tab:repro-pb}
\small\setlength{\tabcolsep}{6pt}
\begin{adjustbox}{max width=\linewidth}
\begin{tabular}{@{}p{.43\linewidth}p{.24\linewidth}p{.24\linewidth}@{}}
\toprule
Setting & SD3 Medium & FLUX.1-dev \\
\midrule
Schedule / retained editing queries & 50 / 33 & 28 / 24 \\
Generation seed & 42 & 0 \\
Source guidance & 3.5 & 1.5 \\
Target guidance & 19 & 6 \\
Guidance mechanism & External classifier-free & Native embedded \\
Support window $w$ & 6 & 6 \\
Source attention layers $\mathcal{L}_{\mathrm{src}}$ & $\{8,12,16\}$ & S13 \\
Target attention layers $\mathcal{L}_{\mathrm{tar}}$ & $\{8,12,16\}$ & D18, S31 \\
Support after initialization & Frozen & Frozen \\
Control mode / proposal strength & Accumulated residual / 1 & Accumulated residual / 1 \\
Support thresholds $(\tau_{\mathrm{lo}},\tau_{\mathrm{hi}})$ & $(0.15,0.45)$ & $(0.35,0.45)$ \\
Preservation $(\lambda_{\mathrm{band}},\lambda_{\mathrm{bg}})$ & $(2,24)$ & $(2,24)$ \\
Normalization quantiles $(q_{\mathrm{lo}},q_{\mathrm{hi}})$ & $(0.05,0.95)$ & $(0.05,0.95)$ \\
Normalization tolerance $\varepsilon_{\mathrm{norm}}$ & $10^{-8}$ & $10^{-8}$ \\
Evidence / core average pooling & $3\times3$ / $3\times3$ & $3\times3$ / $3\times3$ \\
Latent dilation radii $(r_c,r_p)$ & $(1,2)$ & $(1,2)$ \\
RGB threshold $\tau_{\mathrm{RGB}}$ / radius $\rho$ & $0.5$ / 8 pixels & $0.5$ / 4 pixels \\
\bottomrule
\end{tabular}
\end{adjustbox}
\end{table*}

\section{Reproducibility}
\label{app:reproducibility}

\subsection{PB-Flow parameters}
\label{app:repro-pb}
\label{app:repro-support}

Table~\ref{tab:repro-pb} summarizes the defaults for both backbones. We retain the final editing query positions of the pretrained scheduler and sample fresh shared Gaussian noise at each step. VAE encoding uses the posterior mode with the checkpoint's latent scale and shift. Attention is collected for $w$ steps; the $w$-th proposal activates proximal control, and the preservation field remains fixed thereafter.

\subsection{Baseline settings}
\label{app:repro-baselines}

Baseline reproduction follows the original papers and their recommended sampling, guidance, localization, and optimization recipes: FlowEdit~\cite{kulikov2025flowedit}, SAM-Flow~\cite{cui2026sam}, FlowAlign~\cite{kim2026flowalign}, SDEdit~\cite{meng2022sdedit}, and iRFDS~\cite{yang2025rectifiedprior}. The FLUX FlowAlign variant applies the published algorithm with the archived backbone-adapted configuration. 

\subsection{Data and execution}
\label{app:repro-protocol}

Generation uses the FlowEdit benchmark's original prompt pairs, with the same generation seed across methods within each comparison. Source images undergo orientation correction, RGB conversion, and direct resizing to the evaluation resolution. SD3 uses $1024\times1024$ images and float16; FLUX uses $512\times512$ images and bfloat16. All model weights remain fixed. The processed source is the reference for source-fidelity metrics. Runs use NVIDIA GeForce RTX 4090 GPUs.

\section{Supplementary experiments}
\label{app:supplementary-experiments}

\subsection{Evaluation protocol}
\label{app:repro-metrics}

CLIP, LPIPS, DINO, and DreamSim inference uses float32. CLIP-T is cosine similarity between the CLIP~\cite{radford2021learning} embeddings of the edited image and target prompt, while CLIP-I compares edited-image and processed-source embeddings. Equation~\eqref{eq:alignment-reference} defines the contextual source-image/source-prompt reference.

Full-image LPIPS~\cite{zhang2018unreasonable} uses AlexNet with RGB tensors mapped to $[-1,1]$. Background LPIPS aggregates the spatial LPIPS map outside the task's independently annotated rectangle, normalized by valid exterior weight. We exclude tasks whose edits cover too much of the image to leave a suitable background region, leaving 255 of the 280 tasks for background evaluation. The same annotation is used across editors and is independent of predicted support and compositing masks. Tasks without valid exterior regions are omitted only from background aggregation.

DINO similarity uses normalized features from the original DINO ViT-B/16~\cite{caron2021emerging}, with bicubic resize to 256, center crop to 224, and ImageNet normalization. DreamSim~\cite{fu2023dreamsim} uses its official ensemble embedding and cosine distance, with square resize to $224\times224$. Metric weights and processors are shared across methods within each evaluation.

\paragraph{Edit success rate.}
\label{app:repro-esr}

For each backbone, method, and task, we construct a binary question from the source image, edited output, and target description. Codex-6.1 Sol evaluates the question set in ten separate, context-isolated runs, with no judgments shared between runs. Let $y_{ir}\in\{0,1\}$ indicate whether run $r$ judges output $i$ successful. We count an output as successful when at least seven runs judge it successful and compute
\begin{equation}
    \mathrm{ESR}=\frac{100}{N}\sum_{i=1}^{N}
    \mathbf{1}\!\left[\sum_{r=1}^{10}y_{ir}\geq7\right],
    \label{eq:edit-success-rate}
\end{equation}
using all $N=280$ tasks per method. Raw and RGB-composited PB-Flow outputs are evaluated separately.

\paragraph{Aggregation and alignment references.}
\label{app:repro-statistics}

For the full-benchmark comparisons, let $s(I,p)$ denote CLIP cosine similarity. The contextual source-image/source-prompt reference is
\begin{equation}
    \mu_{\mathrm{src}}=\frac{1}{N}\sum_{i=1}^{N}s(I_i^{\mathrm{src}},p_i^{\mathrm{src}}).
    \label{eq:alignment-reference}
\end{equation}

Results are task-weighted arithmetic means over valid measurements. Every valid task receives equal weight. Subset evaluations use the common task set specified in the corresponding table. Methods share the same generation seed and task definitions within each comparison.

For the full-benchmark comparisons, the contextual source-image/source-prompt reference $\mu_{\mathrm{src}}$ is 0.33333 in the SD3 setting and 0.33314 in the FLUX setting. The source-image/target-prompt means are 0.289292 and 0.289097, respectively, providing unedited target-alignment baselines. All methods within a setting share these references. Subset studies report direct comparisons of mean alignment and preservation on their common tasks.

\paragraph{Timing and residual visualization.}
\label{app:repro-timing}

Within each backbone setting, methods are compared in the same hardware and software environment while retaining their native configurations. Generation records for both backbones identify NVIDIA GeForce RTX 4090 GPUs and warmed execution, using float16 for SD3 and bfloat16 for FLUX. Processing time covers source preprocessing, VAE encoding, method-specific localization and editing, and decoding, while SAM-Flow includes scout generation and native image I/O, and RGBc rows additionally include compositing. Table~\ref{\paperlabelprefix tab:main} thus compares the processing costs of native methods under the same environment. The localization ablation fixes downstream editing settings and reports total processing time including scout preparation.

\subsection{Additional qualitative results}
\label{app:qualitative-extra}

\begin{figure*}[tp]
\centering
\begingroup
\setlength{\tabcolsep}{2pt}
\setlength{\panelwidth}{.110\linewidth}
\begin{adjustbox}{max width=\linewidth}
\begin{tabular}{@{}cccccccc@{}}
 & \multicolumn{7}{c}{\small SD3 Medium} \\[2pt]
\scriptsize Source image & \scriptsize FlowEdit & \scriptsize SAM-Flow & \scriptsize FlowAlign & \scriptsize SDEdit & \scriptsize iRFDS & \scriptsize PB-Flow & \scriptsize PB + RGBc \\[3pt]
\includegraphics[width=\panelwidth]{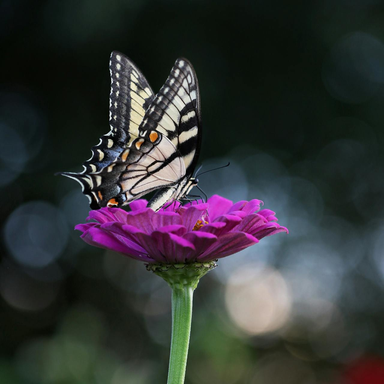} & \includegraphics[width=\panelwidth]{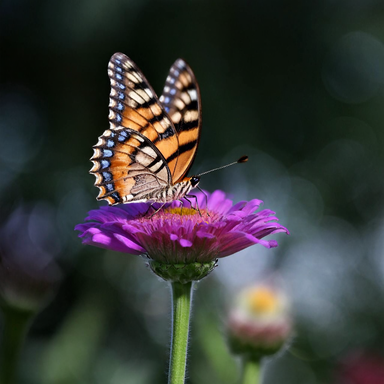} & \includegraphics[width=\panelwidth]{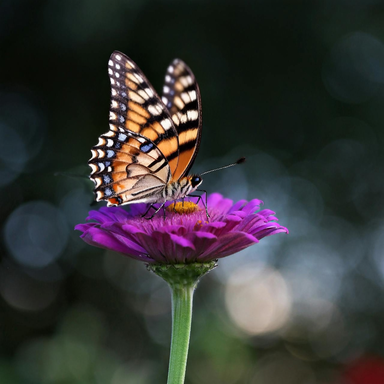} & \includegraphics[width=\panelwidth]{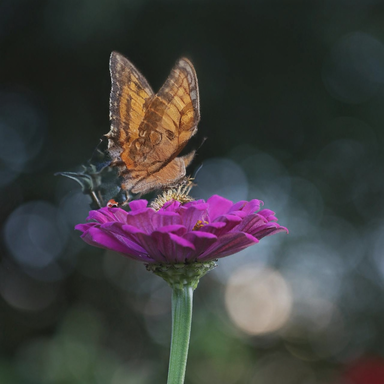} & \includegraphics[width=\panelwidth]{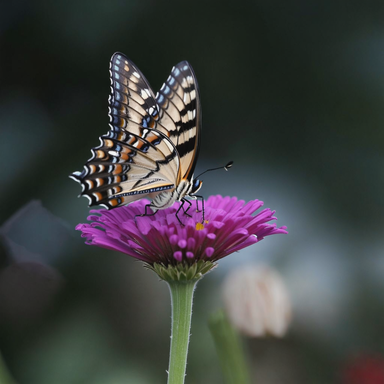} & \includegraphics[width=\panelwidth]{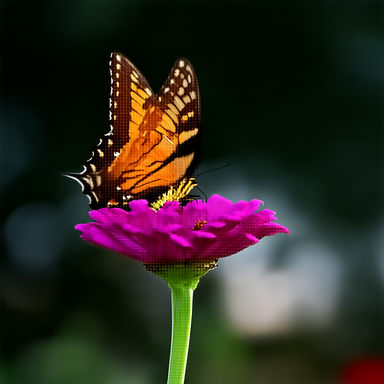} & \includegraphics[width=\panelwidth]{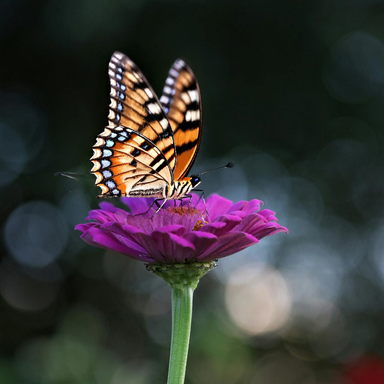} & \includegraphics[width=\panelwidth]{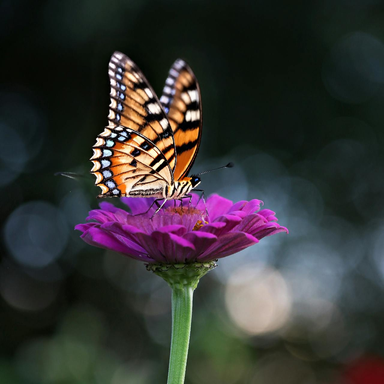} \\[1pt]
 & \includegraphics[width=\panelwidth]{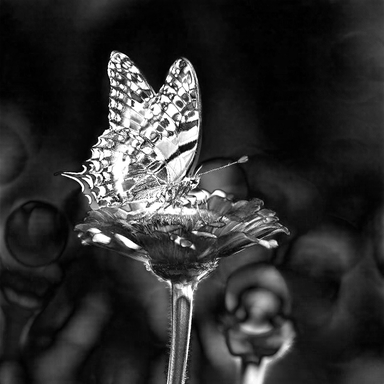} & \includegraphics[width=\panelwidth]{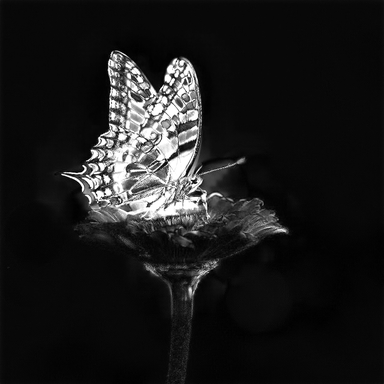} & \includegraphics[width=\panelwidth]{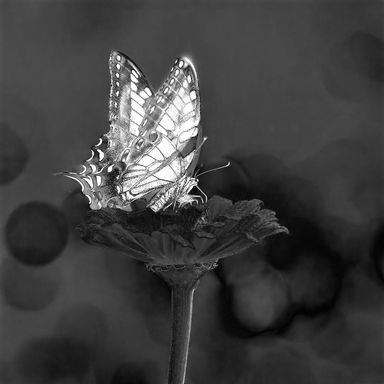} & \includegraphics[width=\panelwidth]{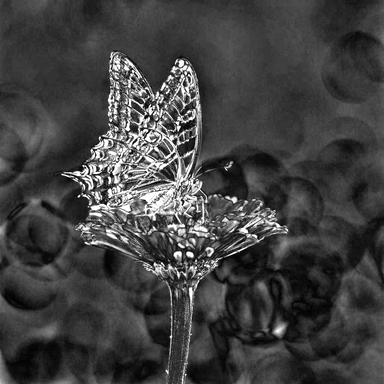} & \includegraphics[width=\panelwidth]{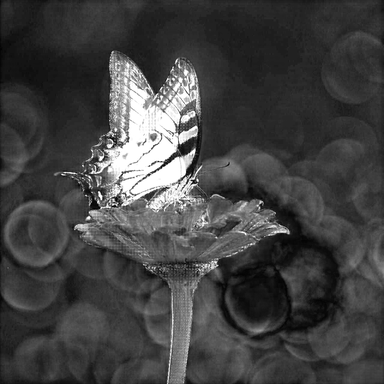} & \includegraphics[width=\panelwidth]{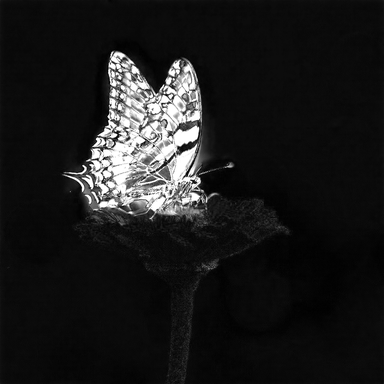} & \includegraphics[width=\panelwidth]{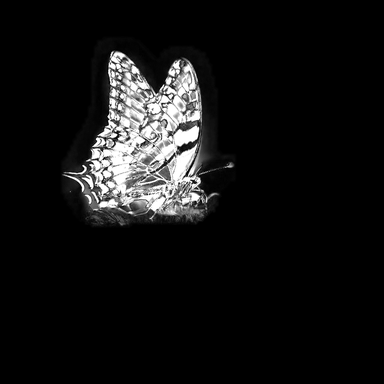} \\[2pt]
\multicolumn{8}{c}{\scriptsize\itshape A \textcolor{red}{butterfly} perched on a purple flower\quad$\rightarrow$\quad An \textcolor{green!55!black}{orange butterfly} perched on a purple flower} \\[7pt]
\includegraphics[width=\panelwidth]{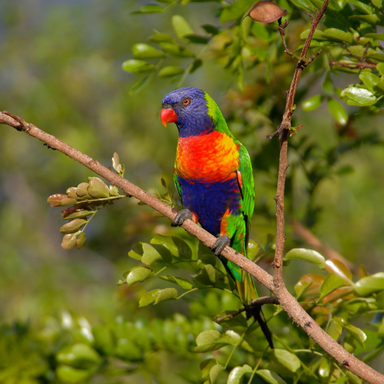} & \includegraphics[width=\panelwidth]{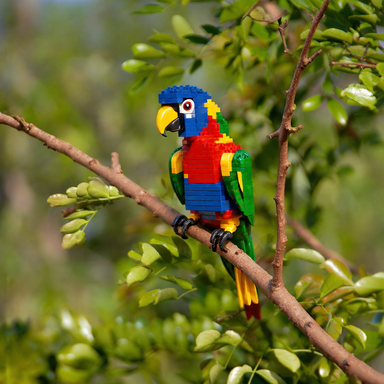} & \includegraphics[width=\panelwidth]{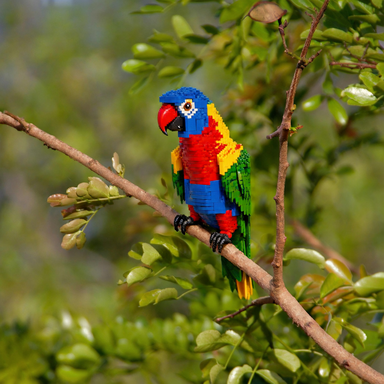} & \includegraphics[width=\panelwidth]{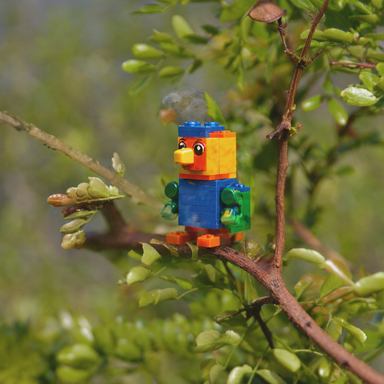} & \includegraphics[width=\panelwidth]{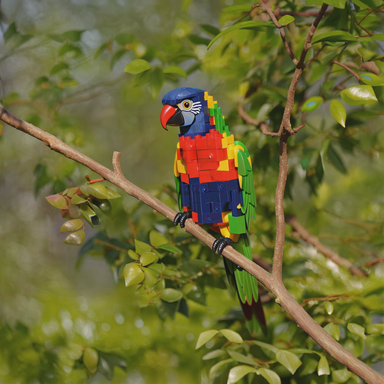} & \includegraphics[width=\panelwidth]{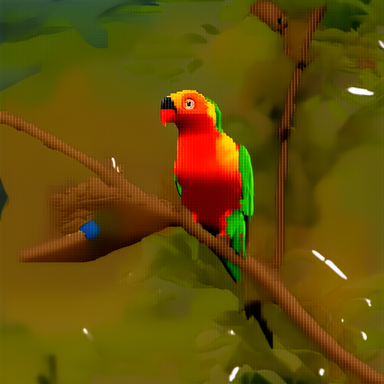} & \includegraphics[width=\panelwidth]{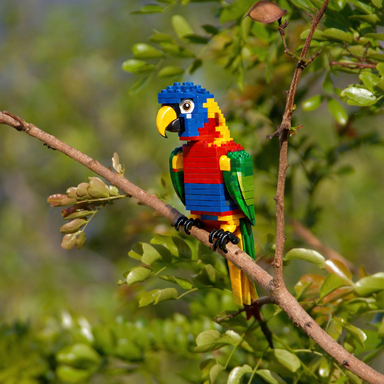} & \includegraphics[width=\panelwidth]{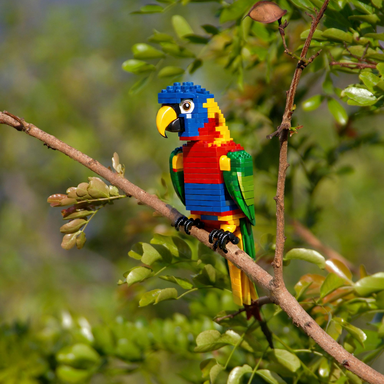} \\[1pt]
 & \includegraphics[width=\panelwidth]{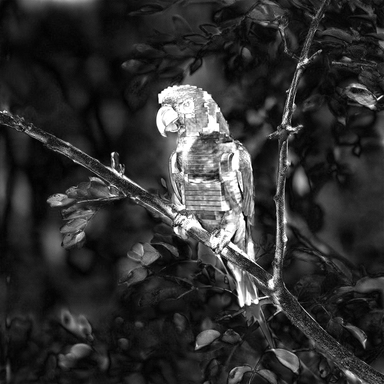} & \includegraphics[width=\panelwidth]{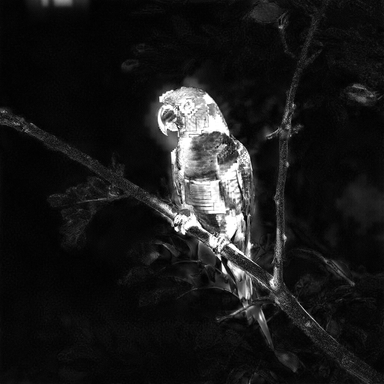} & \includegraphics[width=\panelwidth]{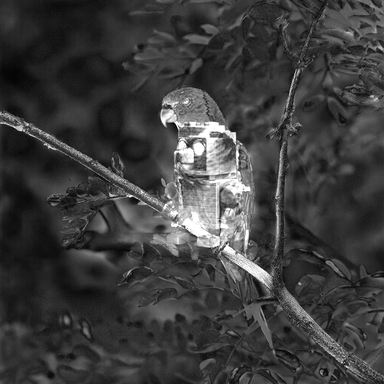} & \includegraphics[width=\panelwidth]{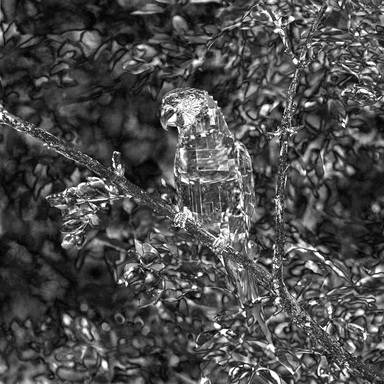} & \includegraphics[width=\panelwidth]{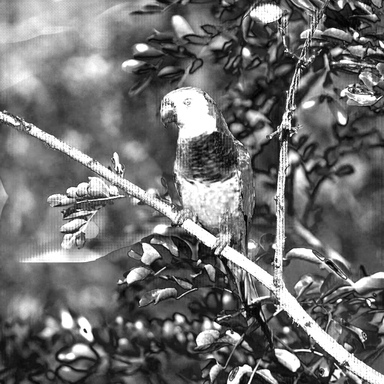} & \includegraphics[width=\panelwidth]{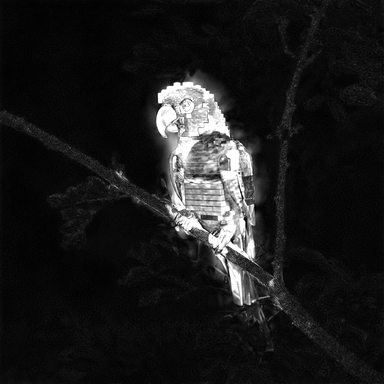} & \includegraphics[width=\panelwidth]{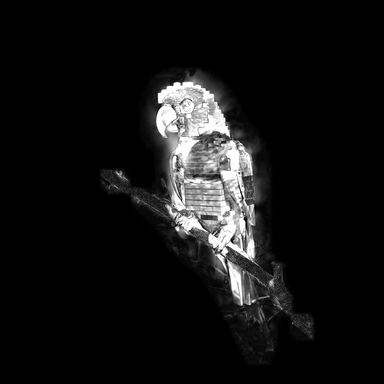} \\[2pt]
\multicolumn{8}{c}{\scriptsize\itshape A colorful \textcolor{red}{parrot} on a tree branch\quad$\rightarrow$\quad A colorful \textcolor{green!55!black}{lego parrot} on a tree branch} \\[7pt]
\includegraphics[width=\panelwidth]{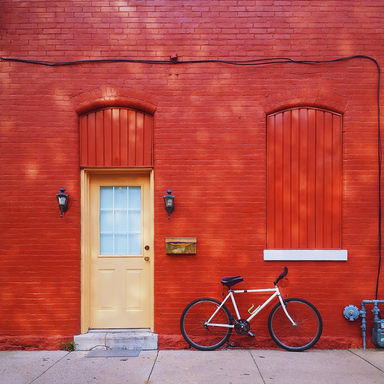} & \includegraphics[width=\panelwidth]{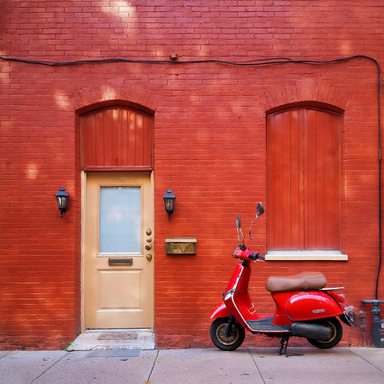} & \includegraphics[width=\panelwidth]{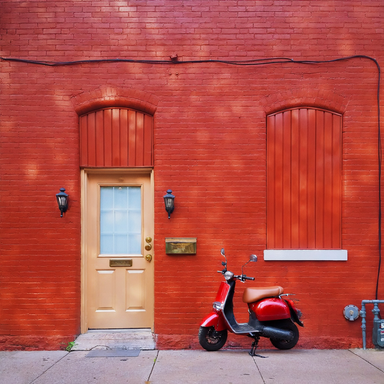} & \includegraphics[width=\panelwidth]{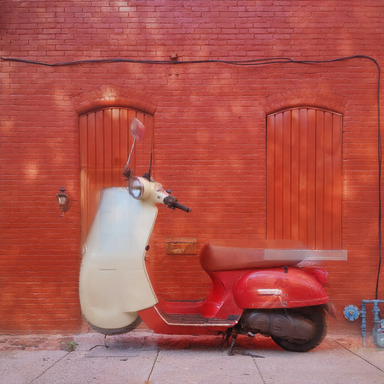} & \includegraphics[width=\panelwidth]{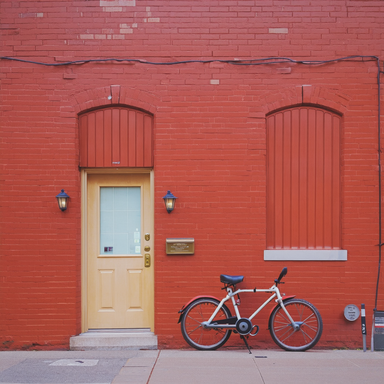} & \includegraphics[width=\panelwidth]{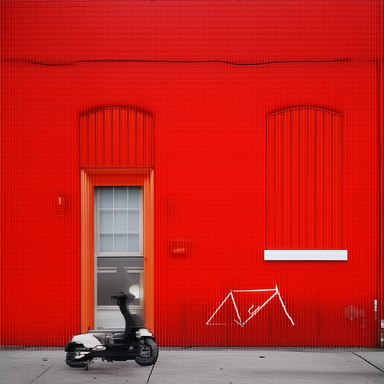} & \includegraphics[width=\panelwidth]{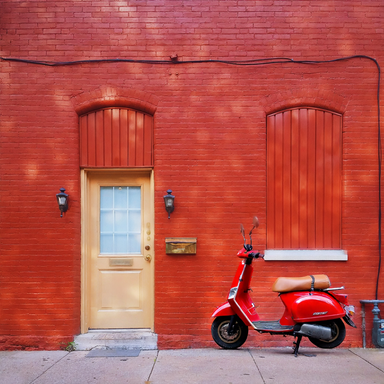} & \includegraphics[width=\panelwidth]{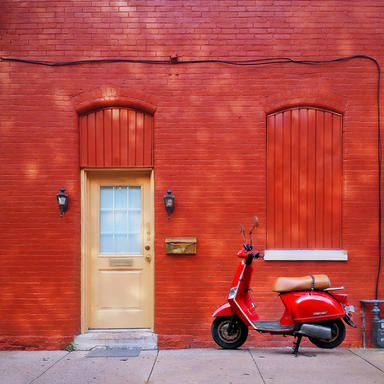} \\[1pt]
 & \includegraphics[width=\panelwidth]{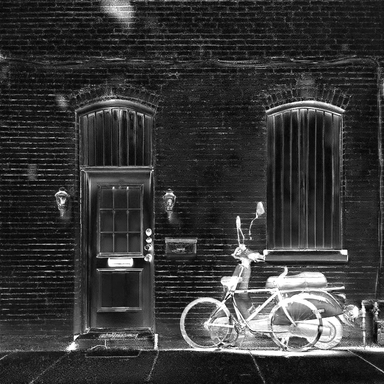} & \includegraphics[width=\panelwidth]{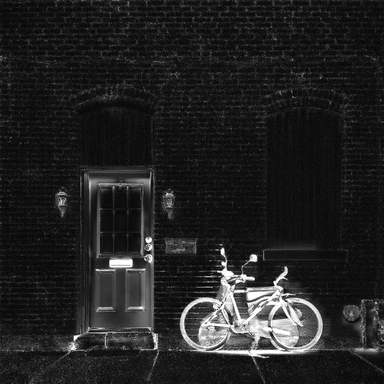} & \includegraphics[width=\panelwidth]{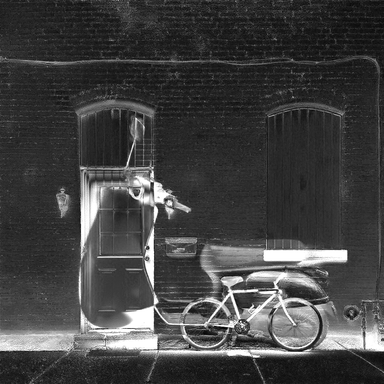} & \includegraphics[width=\panelwidth]{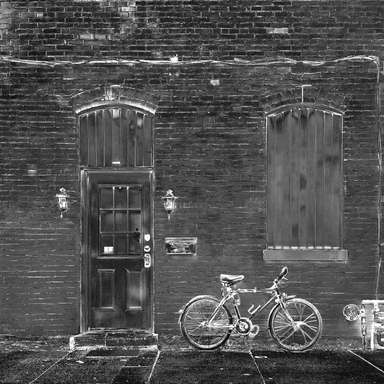} & \includegraphics[width=\panelwidth]{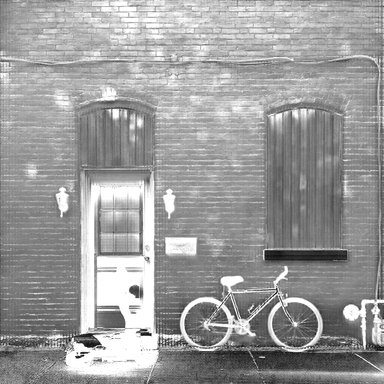} & \includegraphics[width=\panelwidth]{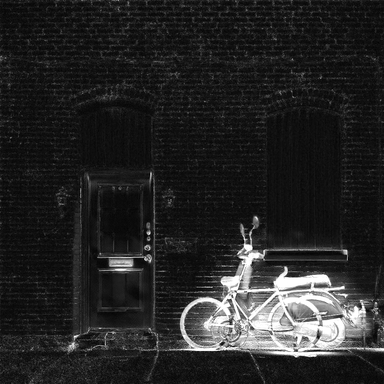} & \includegraphics[width=\panelwidth]{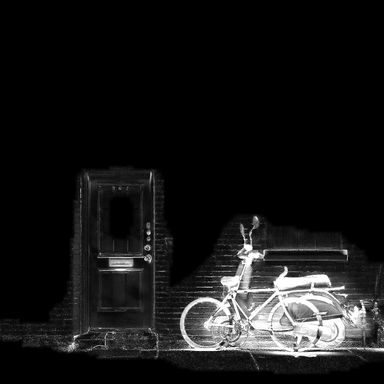} \\[2pt]
\multicolumn{8}{c}{\scriptsize\itshape A \textcolor{red}{bicycle} in front of a red brick building\quad$\rightarrow$\quad A \textcolor{green!55!black}{scooter} in front of a red brick building} \\[7pt]
\includegraphics[width=\panelwidth]{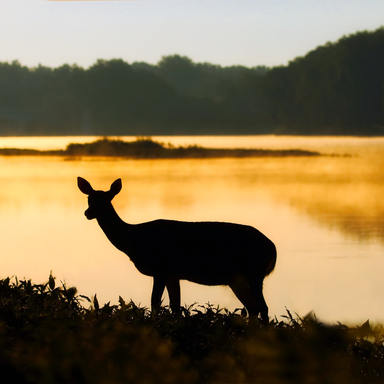} & \includegraphics[width=\panelwidth]{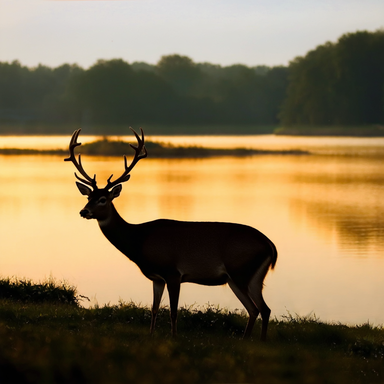} & \includegraphics[width=\panelwidth]{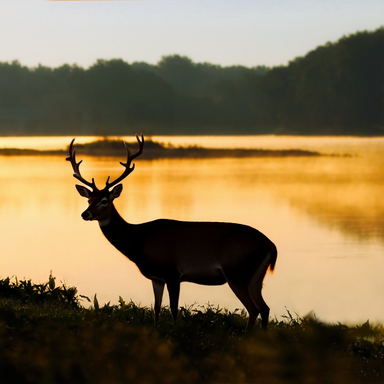} & \includegraphics[width=\panelwidth]{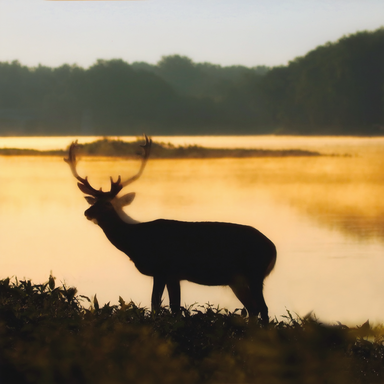} & \includegraphics[width=\panelwidth]{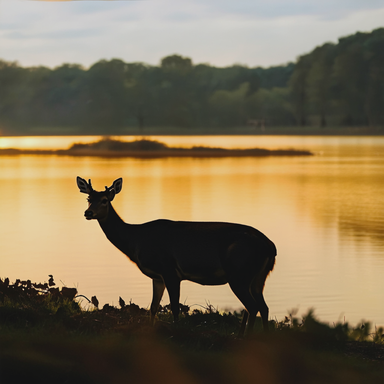} & \includegraphics[width=\panelwidth]{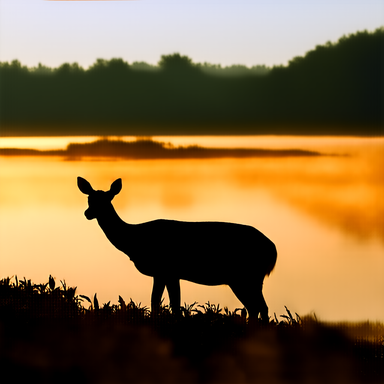} & \includegraphics[width=\panelwidth]{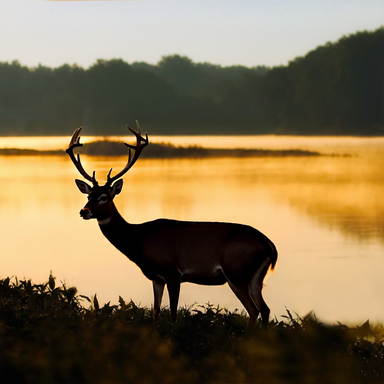} & \includegraphics[width=\panelwidth]{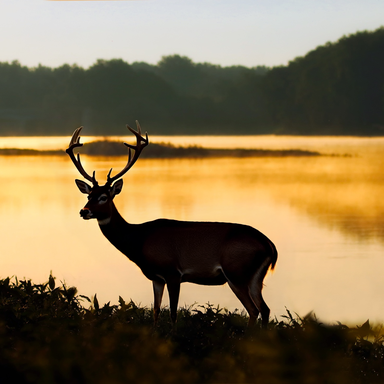} \\[1pt]
 & \includegraphics[width=\panelwidth]{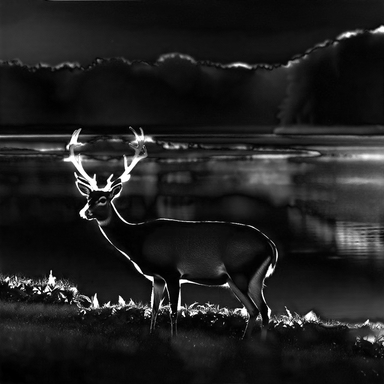} & \includegraphics[width=\panelwidth]{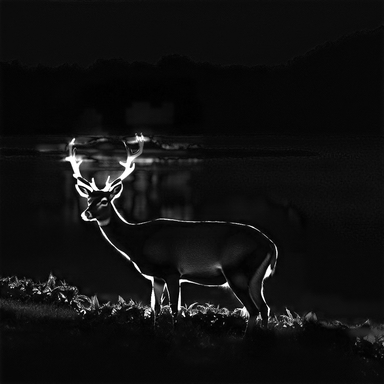} & \includegraphics[width=\panelwidth]{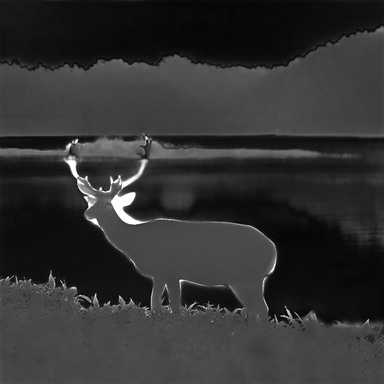} & \includegraphics[width=\panelwidth]{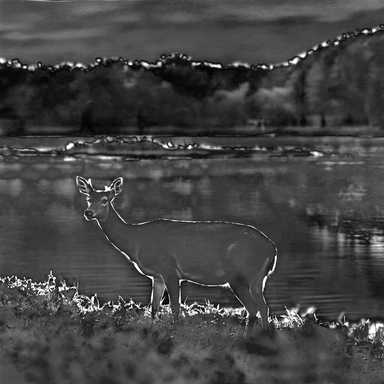} & \includegraphics[width=\panelwidth]{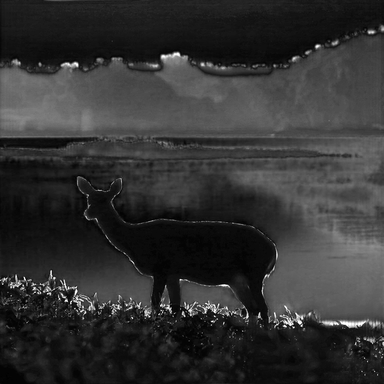} & \includegraphics[width=\panelwidth]{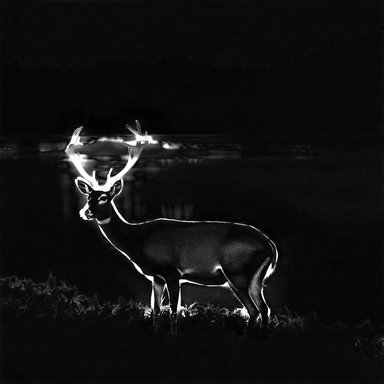} & \includegraphics[width=\panelwidth]{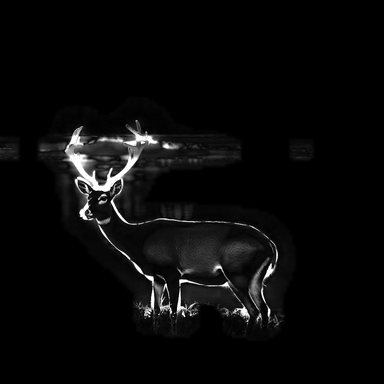} \\[2pt]
\multicolumn{8}{c}{\scriptsize\itshape A \textcolor{red}{deer silhouette} by a lake at sunset\quad$\rightarrow$\quad A \textcolor{green!55!black}{male deer silhouette with antlers} by a lake at sunset} \\[7pt]
\end{tabular}
\end{adjustbox}
\endgroup
\caption{Additional qualitative results on SD3 Medium. Each example includes edited images and source-relative pixel differences. Red and green highlight source and target concepts in shortened prompts.}
\label{fig:qualitative-extra}
\end{figure*}

\begin{figure*}[tp]
\centering
\begingroup
\setlength{\tabcolsep}{2pt}
\setlength{\panelwidth}{.114\linewidth}
\begin{adjustbox}{max width=\linewidth}
\begin{tabular}{@{}ccccccc@{}}
 & \multicolumn{6}{c}{\small FLUX.1-dev} \\[2pt]
\scriptsize Source image & \scriptsize FlowEdit & \scriptsize SAM-Flow & \scriptsize FlowAlign & \scriptsize SDEdit & \scriptsize PB-Flow & \scriptsize PB + RGBc \\[3pt]
\includegraphics[width=\panelwidth]{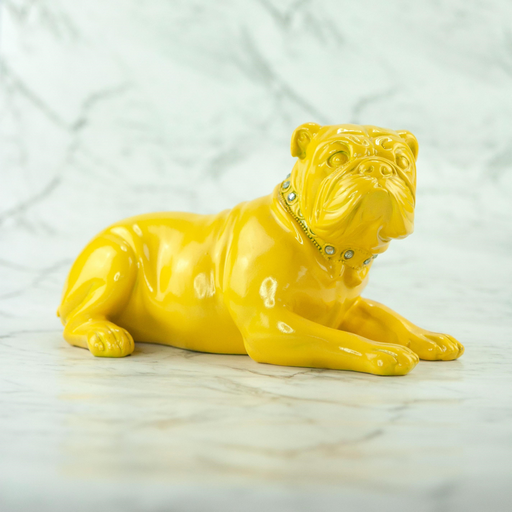} & \includegraphics[width=\panelwidth]{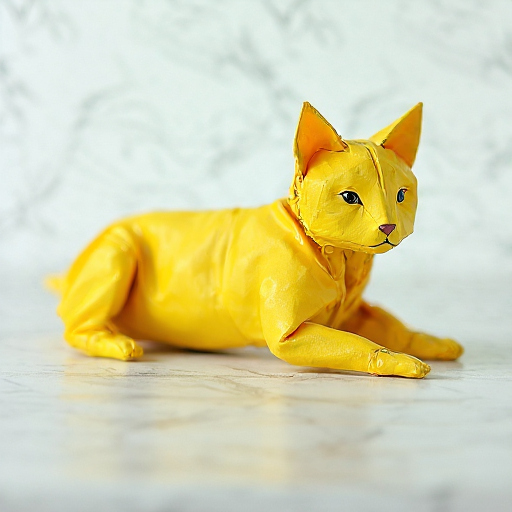} & \includegraphics[width=\panelwidth]{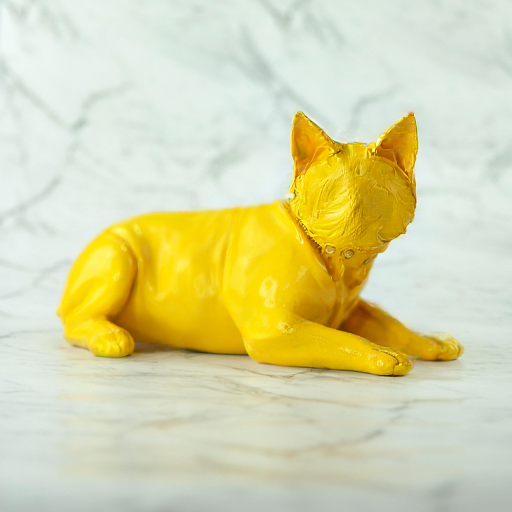} & \includegraphics[width=\panelwidth]{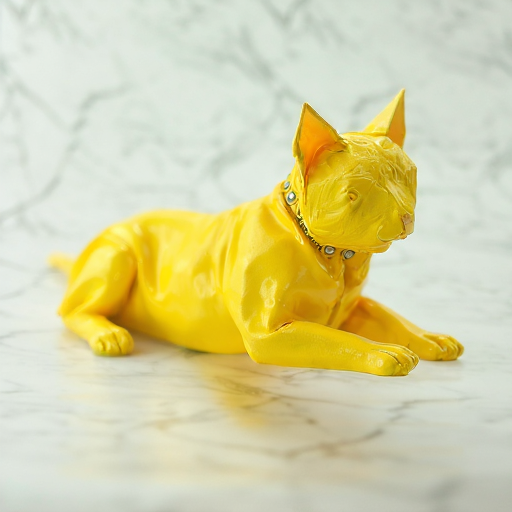} & \includegraphics[width=\panelwidth]{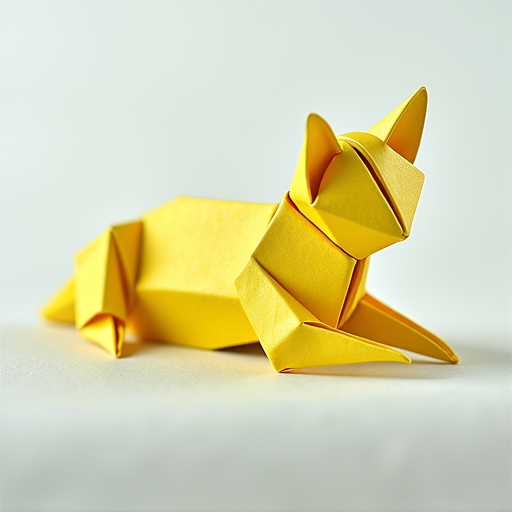} & \includegraphics[width=\panelwidth]{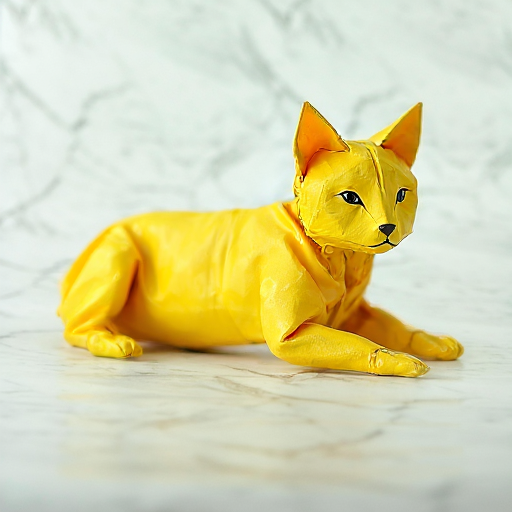} & \includegraphics[width=\panelwidth]{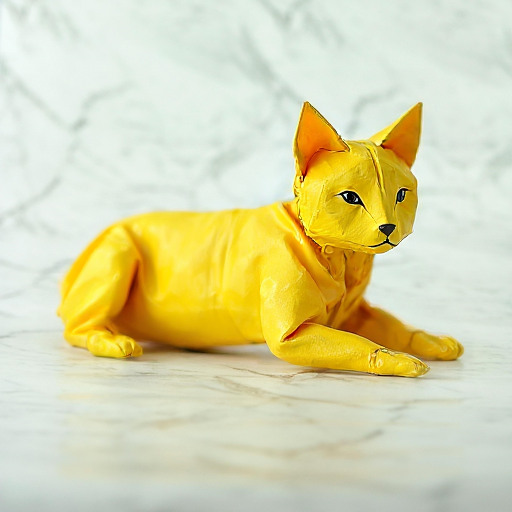} \\[1pt]
 & \includegraphics[width=\panelwidth]{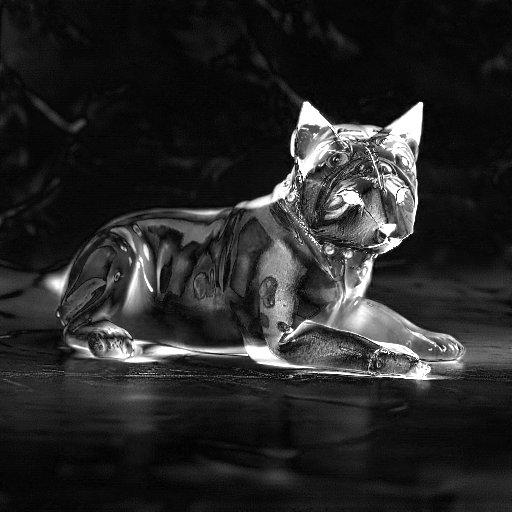} & \includegraphics[width=\panelwidth]{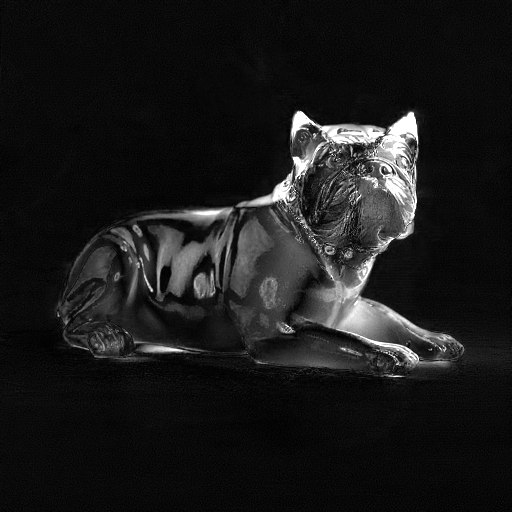} & \includegraphics[width=\panelwidth]{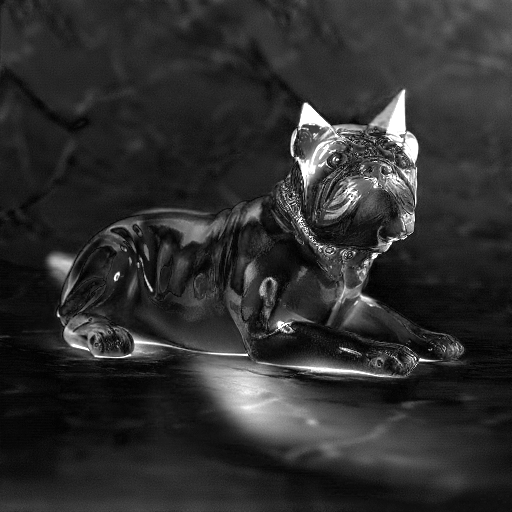} & \includegraphics[width=\panelwidth]{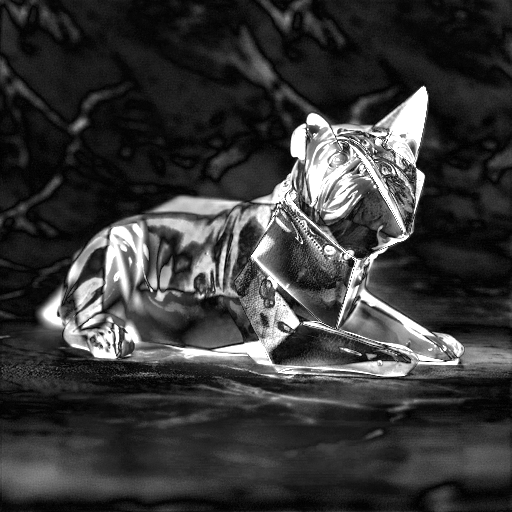} & \includegraphics[width=\panelwidth]{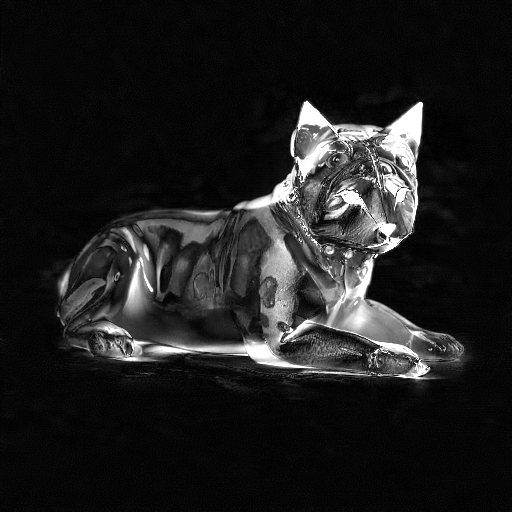} & \includegraphics[width=\panelwidth]{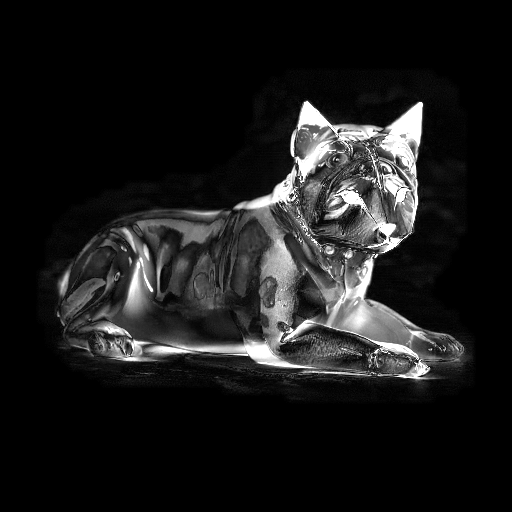} \\[2pt]
\multicolumn{7}{c}{\scriptsize\itshape A small yellow \textcolor{red}{shiny dog figurine}\quad$\rightarrow$\quad A small yellow \textcolor{green!55!black}{origami cat}} \\[7pt]
\includegraphics[width=\panelwidth]{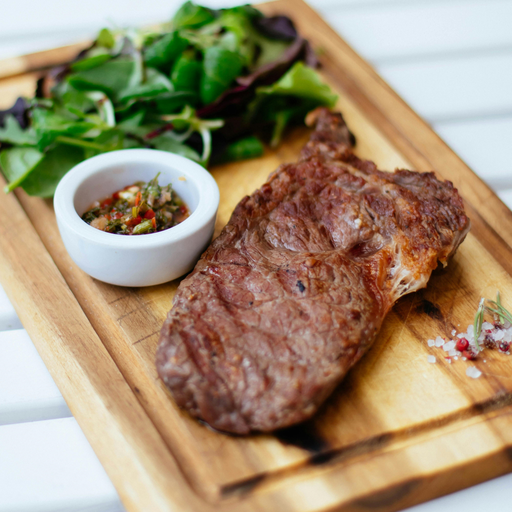} & \includegraphics[width=\panelwidth]{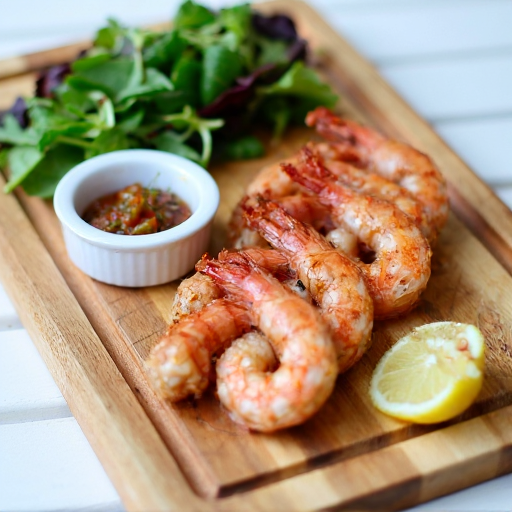} & \includegraphics[width=\panelwidth]{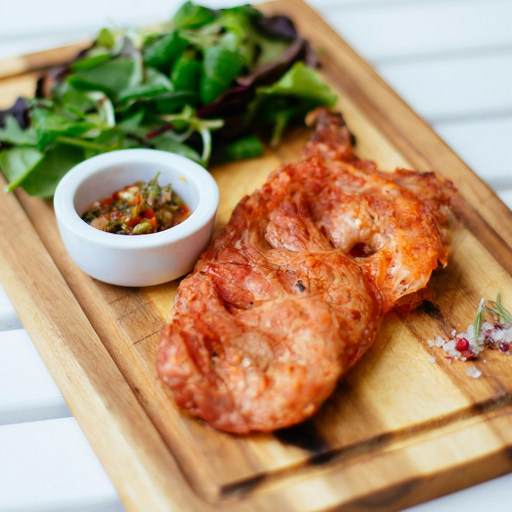} & \includegraphics[width=\panelwidth]{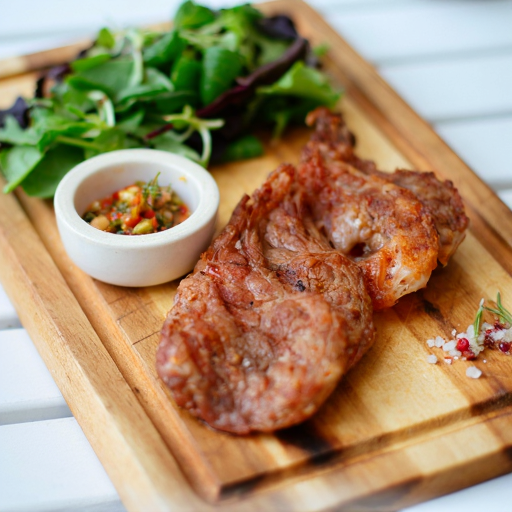} & \includegraphics[width=\panelwidth]{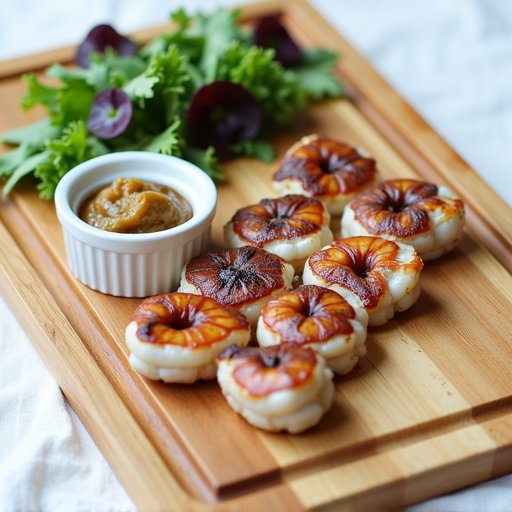} & \includegraphics[width=\panelwidth]{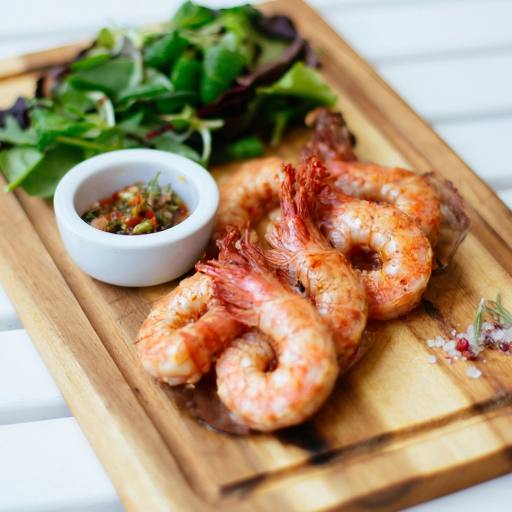} & \includegraphics[width=\panelwidth]{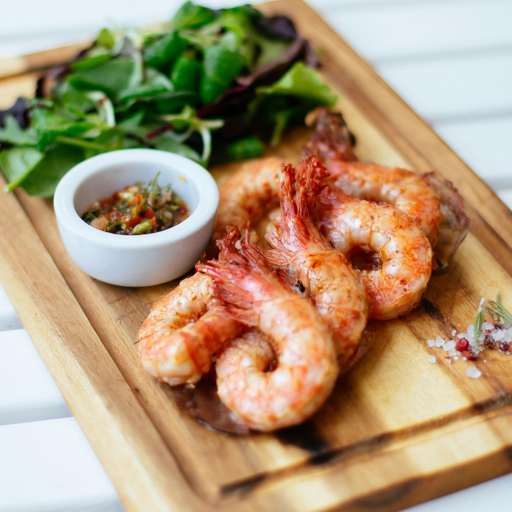} \\[1pt]
 & \includegraphics[width=\panelwidth]{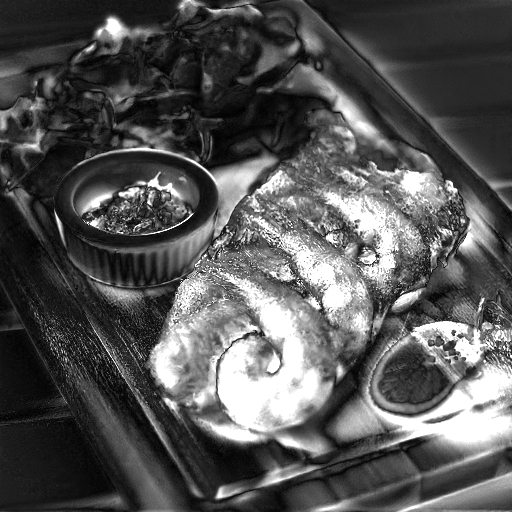} & \includegraphics[width=\panelwidth]{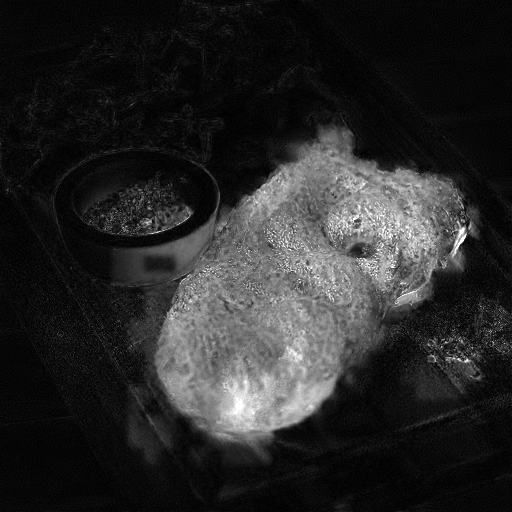} & \includegraphics[width=\panelwidth]{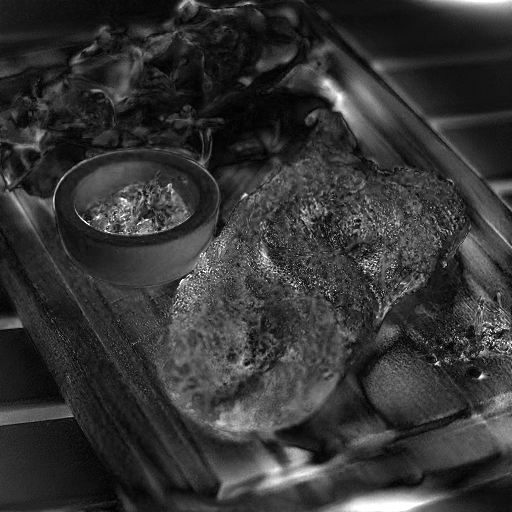} & \includegraphics[width=\panelwidth]{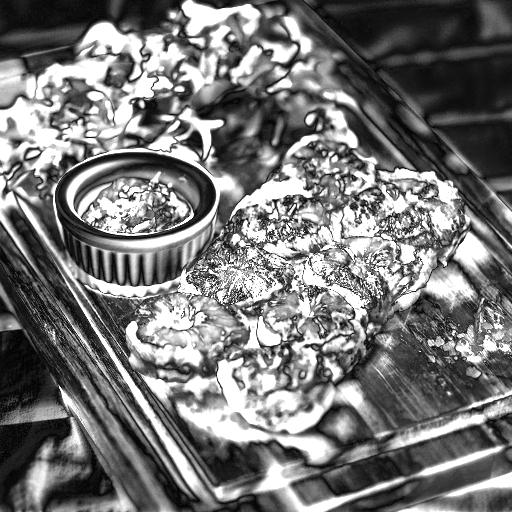} & \includegraphics[width=\panelwidth]{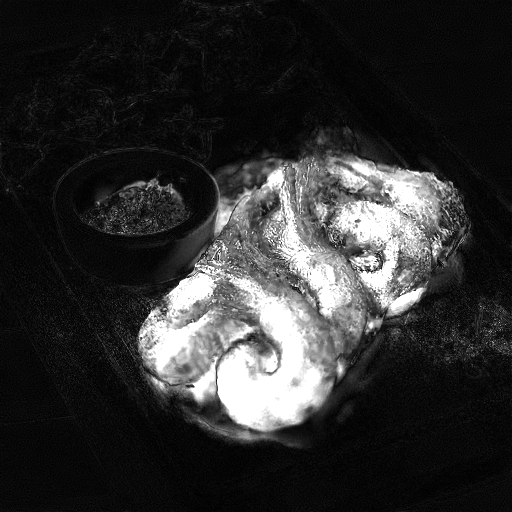} & \includegraphics[width=\panelwidth]{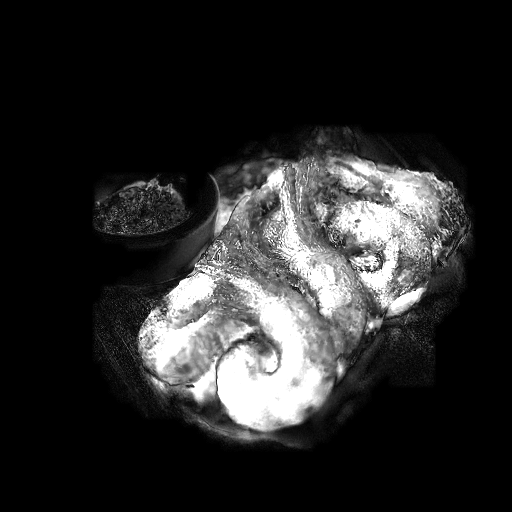} \\[2pt]
\multicolumn{7}{c}{\scriptsize\itshape A \textcolor{red}{steak} with a side of leaf salad\quad$\rightarrow$\quad \textcolor{green!55!black}{Shrimps} with a side of leaf salad} \\[7pt]
\includegraphics[width=\panelwidth]{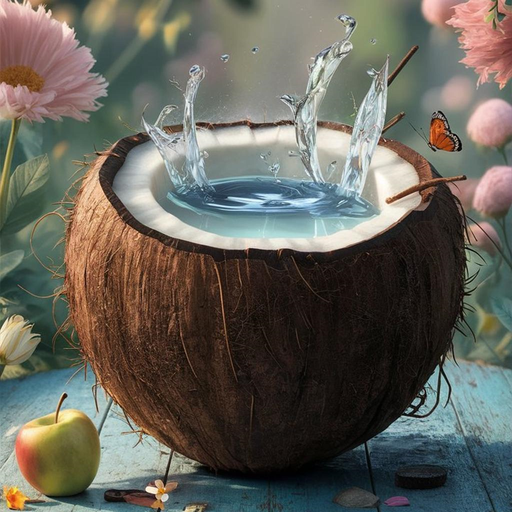} & \includegraphics[width=\panelwidth]{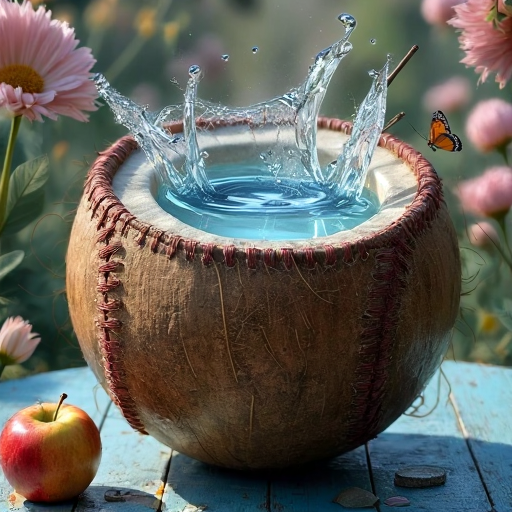} & \includegraphics[width=\panelwidth]{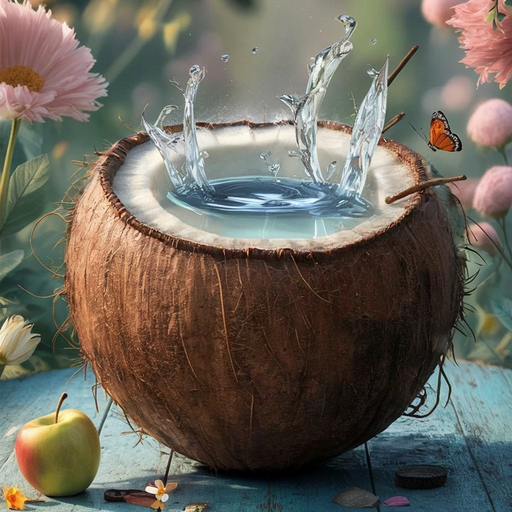} & \includegraphics[width=\panelwidth]{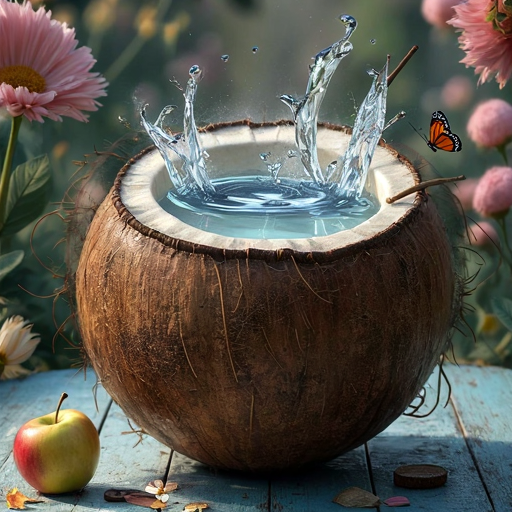} & \includegraphics[width=\panelwidth]{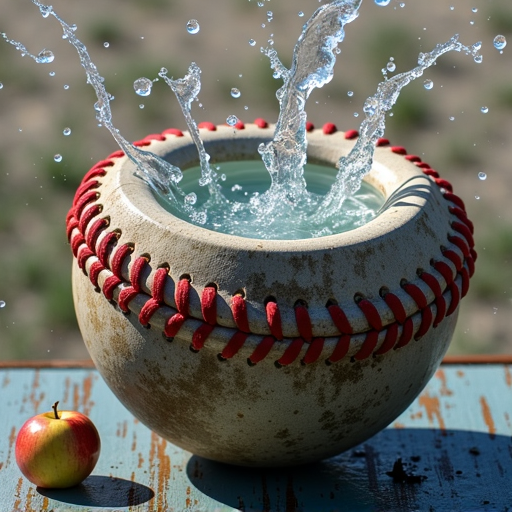} & \includegraphics[width=\panelwidth]{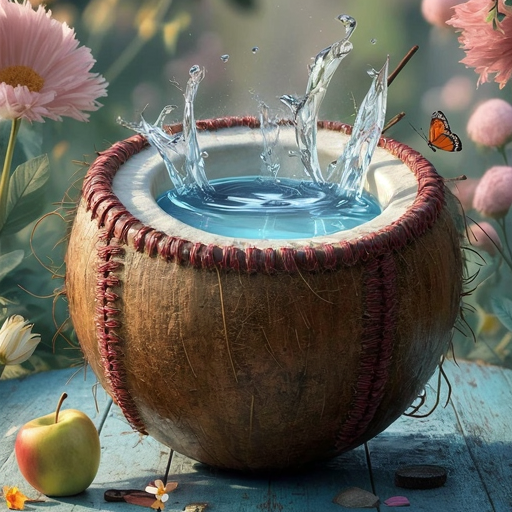} & \includegraphics[width=\panelwidth]{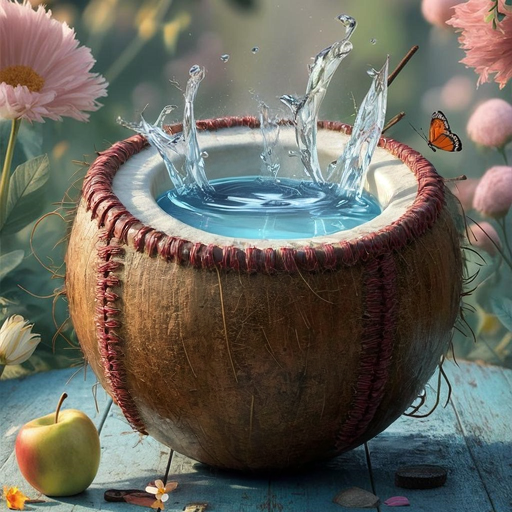} \\[1pt]
 & \includegraphics[width=\panelwidth]{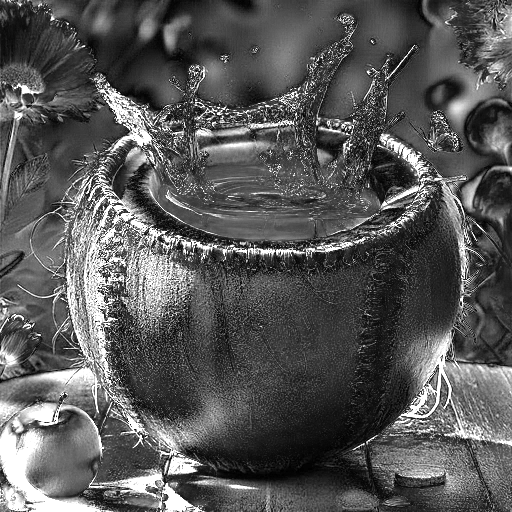} & \includegraphics[width=\panelwidth]{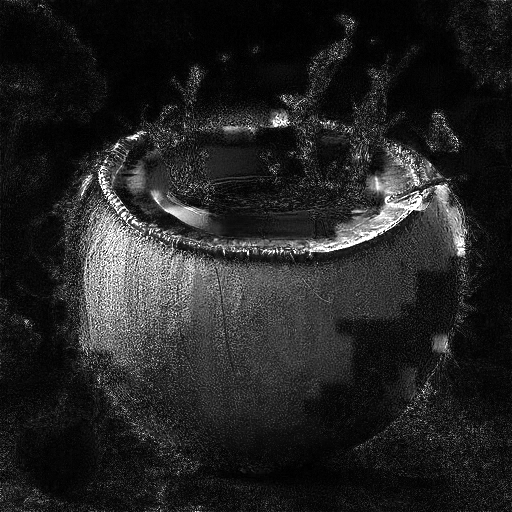} & \includegraphics[width=\panelwidth]{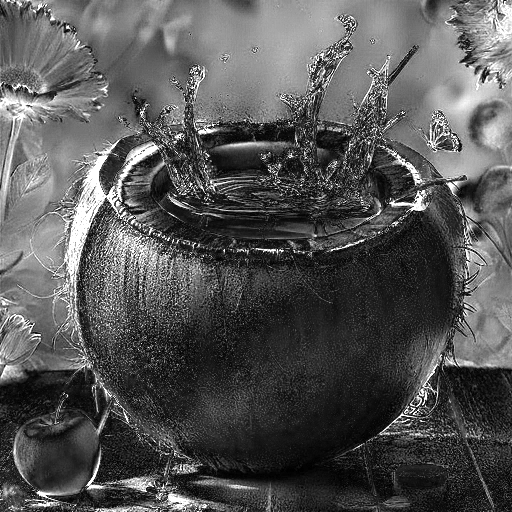} & \includegraphics[width=\panelwidth]{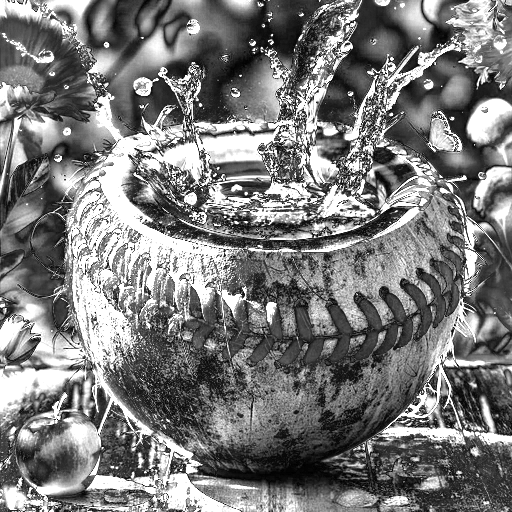} & \includegraphics[width=\panelwidth]{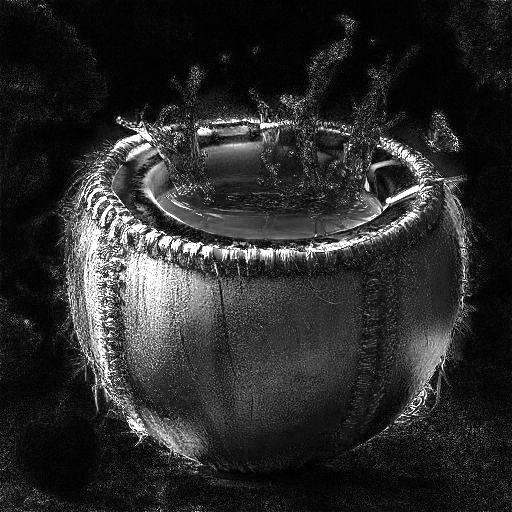} & \includegraphics[width=\panelwidth]{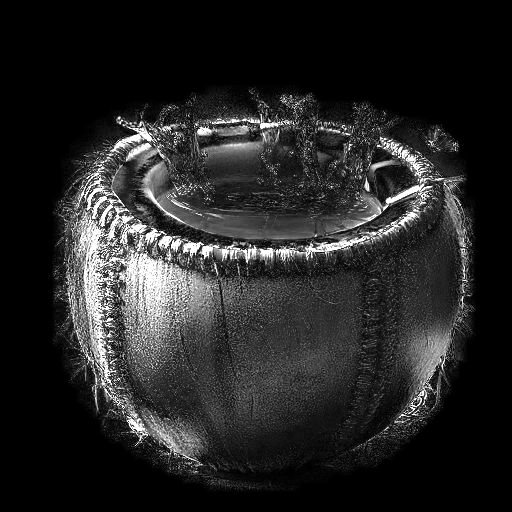} \\[2pt]
\multicolumn{7}{c}{\scriptsize\itshape A \textcolor{red}{coconut} filled with water\quad$\rightarrow$\quad A \textcolor{green!55!black}{baseball} filled with water} \\[7pt]
\includegraphics[width=\panelwidth]{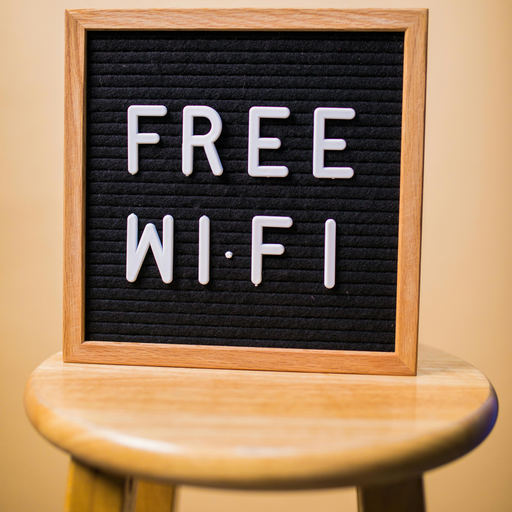} & \includegraphics[width=\panelwidth]{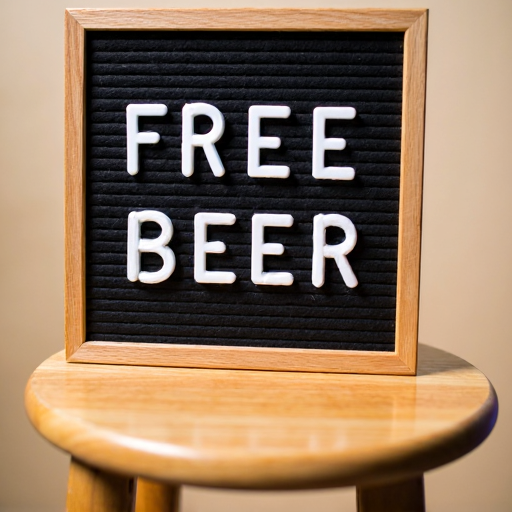} & \includegraphics[width=\panelwidth]{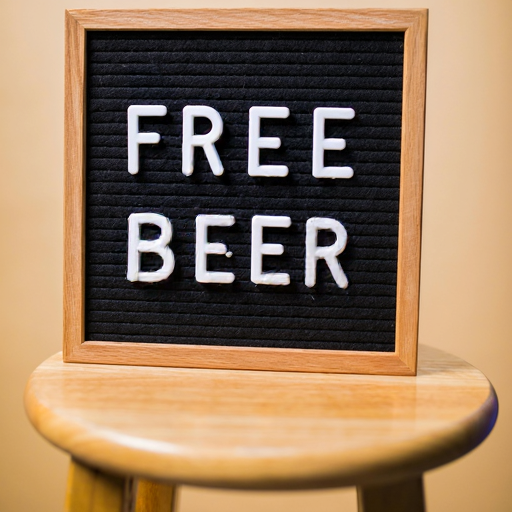} & \includegraphics[width=\panelwidth]{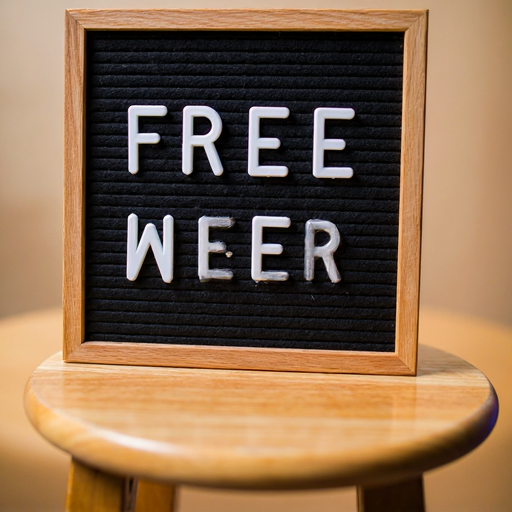} & \includegraphics[width=\panelwidth]{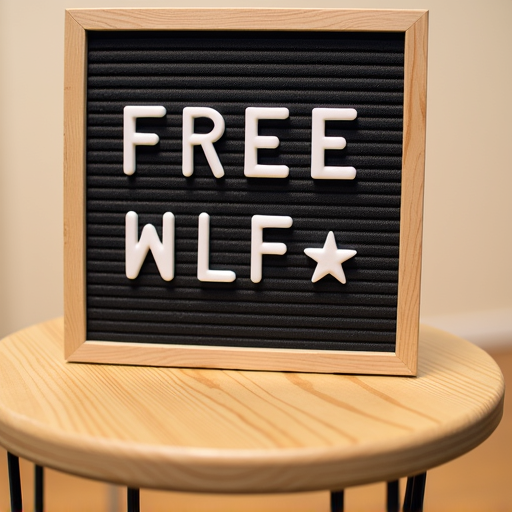} & \includegraphics[width=\panelwidth]{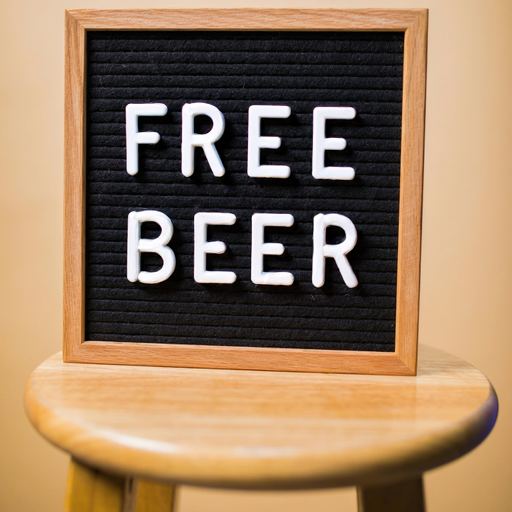} & \includegraphics[width=\panelwidth]{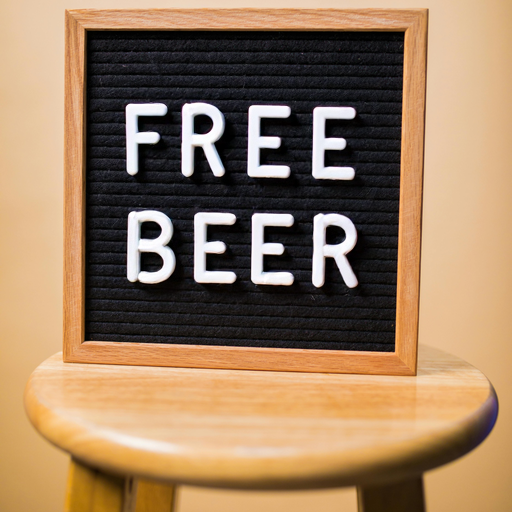} \\[1pt]
 & \includegraphics[width=\panelwidth]{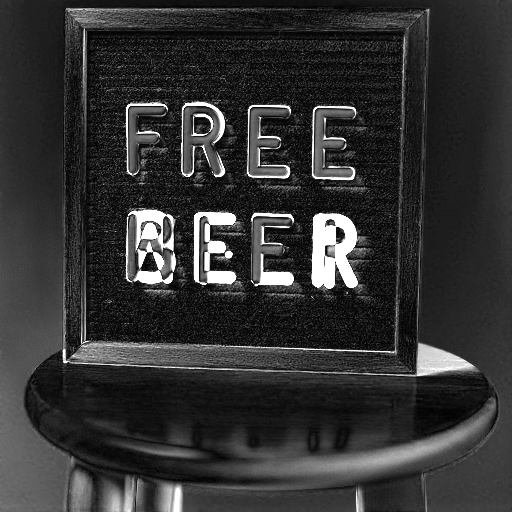} & \includegraphics[width=\panelwidth]{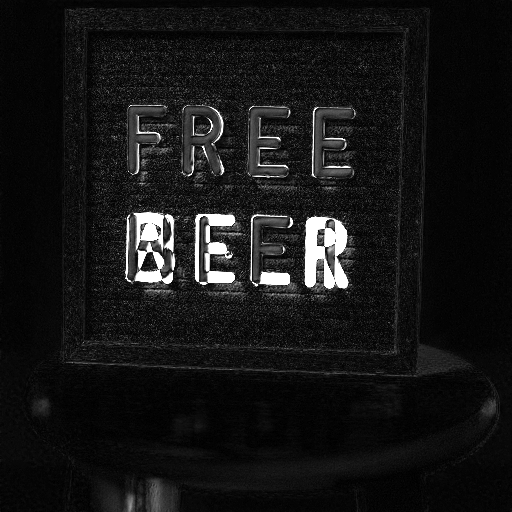} & \includegraphics[width=\panelwidth]{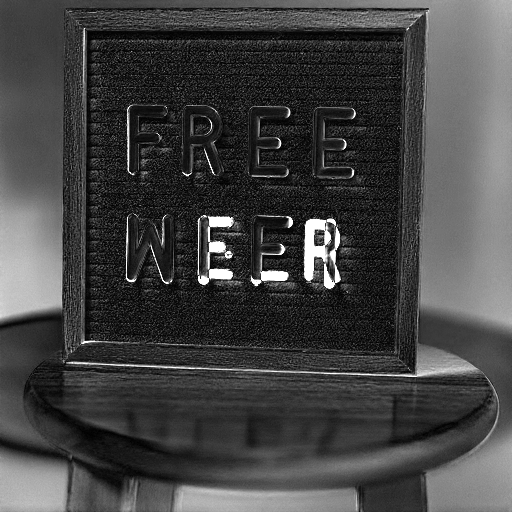} & \includegraphics[width=\panelwidth]{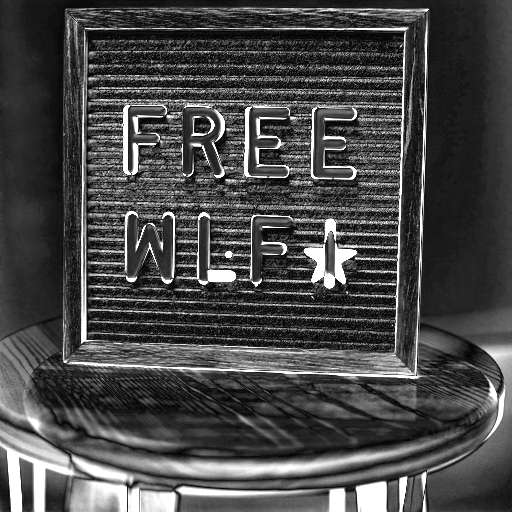} & \includegraphics[width=\panelwidth]{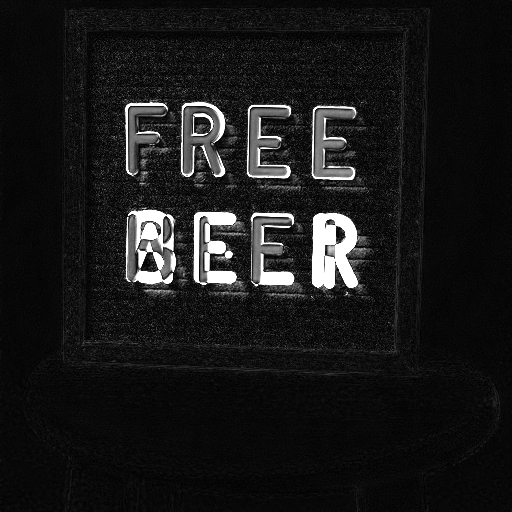} & \includegraphics[width=\panelwidth]{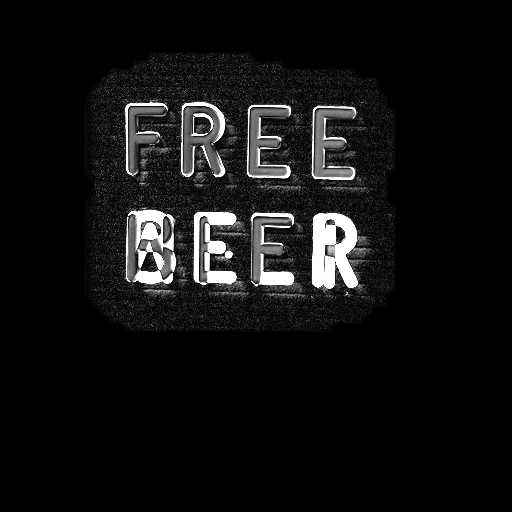} \\[2pt]
\multicolumn{7}{c}{\scriptsize\itshape A wooden-framed sign reading FREE \textcolor{red}{WI-FI}\quad$\rightarrow$\quad A wooden-framed sign reading FREE \textcolor{green!55!black}{BEER}} \\[7pt]
\end{tabular}
\end{adjustbox}
\endgroup
\caption{Additional qualitative results on FLUX.1-dev. Each example includes edited images and source-relative pixel differences. Red and green highlight source and target concepts in shortened prompts.}
\label{fig:qualitative-flux}
\end{figure*}

Figures~\ref{fig:qualitative-extra} and~\ref{fig:qualitative-flux} supplement the main comparison with four examples each on SD3 Medium and FLUX.1-dev, covering object replacement, material editing, and attribute editing. Both figures use the main figure's source-relative difference scale.

PB-Flow realizes the requested changes while concentrating differences on the edited objects. The surrounding flower and foliage, tree branch and foliage, building facade, and lakeside background remain well preserved, while RGBc further suppresses exterior changes.

\subsection{Controlled experimental settings}
\label{app:repro-variants}

Controlled studies use the primary SD3 configuration and the same generation seed as the main SD3 experiment. Global residual control applies uniform $\kappa=24$. Spatial increment and residual control share the same frozen field. Guidance, noise, and control onset are shared within each comparison. Source-only, target-only, and joint localization use the same downstream editor. Full-scout localization replaces early target evidence with attention from a complete FlowEdit output. Its reported total time includes scout preparation and downstream editing.

\subsection{State recurrence and blending coefficients}
\label{app:recurrence}

We cross dual-state and projected-state recurrence with fixed and step-dependent spatial blending (Table~\ref{tab:recurrence-full}). The four variants share frozen support, guidance, noise, control onset, and query budgets, and use projected states for model queries and final decoding. Fixed blending uses $\eta=(1+0.02\kappa)^{-1}$ and step-dependent blending uses $\eta_k=(1+h_k\kappa)^{-1}$. All outputs are raw.

\begin{table*}[t]
\centering
\caption{Complete factorial comparison of state recurrence and shrinkage coefficient rules. Both mechanisms use source anchoring and projected-state model queries. All outputs are raw.}
\label{tab:recurrence-full}
\small\setlength{\tabcolsep}{3pt}
\begin{adjustbox}{max width=\linewidth}
\begin{tabular}{@{}lllrrrrrr@{}}
\toprule
Variant & Recurrence & Coefficient & CLIP-T $\uparrow$ & BG LPIPS $\downarrow$ & LPIPS $\downarrow$ & CLIP-I $\uparrow$ & DINO $\uparrow$ & DreamSim $\downarrow$ \\
\midrule
Dual-state anchor & Unprojected & Fixed & 0.34746 & 0.08857 & 0.21062 & 0.86019 & 0.70216 & 0.27108 \\
Dual-state anchor & Unprojected & Step-dependent & 0.34805 & 0.09802 & 0.21790 & 0.85830 & 0.70113 & 0.27206 \\
Recurrent anchor & Projected & Fixed & 0.34392 & 0.02598 & 0.14402 & 0.87391 & 0.73231 & 0.24732 \\
\rowcolor{gray!10} Recurrent anchor (PB) & Projected & Step-dependent & 0.34293 & 0.02311 & 0.13263 & 0.87747 & 0.74222 & 0.24055 \\
\bottomrule
\end{tabular}
\end{adjustbox}
\end{table*}

Projected-state recurrence strengthens background preservation under both coefficient rules. Step-dependent blending favors preservation within projected recurrence and target alignment within dual-state recurrence, showing how recurrence and blending jointly set the editing balance.

\subsection{Control-strength sweep}
\label{app:control-sweep}

We evaluate global residual, spatial increment, and spatial residual control over $s\in\{1/16,1/8,1/4,1/2,1,2,4,8\}$, together with a shared no-control baseline. Table~\ref{tab:control} reports all-task alignment and both metrics on the common background-valid subset.

\begin{table*}[t]
\centering
\caption{Complete control-strength sweep on SD3 Medium, with RGBc disabled. The shared baseline and all completed configurations are included.}
\label{tab:control}
\small\setlength{\tabcolsep}{8pt}
\begin{adjustbox}{max width=\linewidth}
\begin{tabular}{@{}lrrr@{}}
\toprule
Control / strength $s$ & CLIP-T (all) & CLIP-T (BG set) & BG LPIPS \\
\midrule
No control ($s=0$) & 0.34905 & 0.35023 & 0.17221 \\
\midrule
\multicolumn{4}{l}{\textbf{Global state}} \\
$1/16$ & 0.32841 & 0.32874 & 0.06852 \\
$1/8$ & 0.30288 & 0.30276 & 0.03490 \\
$1/4$ & 0.29148 & 0.29155 & 0.02131 \\
$1/2$ & 0.28925 & 0.28934 & 0.01844 \\
$1$ & 0.28899 & 0.28901 & 0.01777 \\
$2$ & 0.28875 & 0.28874 & 0.01759 \\
$4$ & 0.28872 & 0.28872 & 0.01754 \\
$8$ & 0.28869 & 0.28870 & 0.01752 \\
\midrule
\multicolumn{4}{l}{\textbf{Spatial increment}} \\
$1/16$ & 0.34862 & 0.34978 & 0.16052 \\
$1/8$ & 0.34856 & 0.34971 & 0.15010 \\
$1/4$ & 0.34810 & 0.34926 & 0.13285 \\
$1/2$ & 0.34758 & 0.34874 & 0.10807 \\
$1$ & 0.34671 & 0.34785 & 0.08050 \\
$2$ & 0.34586 & 0.34698 & 0.05700 \\
$4$ & 0.34554 & 0.34669 & 0.04182 \\
$8$ & 0.34479 & 0.34591 & 0.03337 \\
\midrule
\multicolumn{4}{l}{\textbf{Spatial state}} \\
$1/16$ & 0.34688 & 0.34802 & 0.07716 \\
$1/8$ & 0.34578 & 0.34685 & 0.04628 \\
$1/4$ & 0.34493 & 0.34608 & 0.03243 \\
$1/2$ & 0.34415 & 0.34545 & 0.02709 \\
\rowcolor{gray!10} $1$ & 0.34293 & 0.34411 & 0.02311 \\
$2$ & 0.34127 & 0.34236 & 0.02058 \\
$4$ & 0.34023 & 0.34139 & 0.01967 \\
$8$ & 0.33979 & 0.34104 & 0.01940 \\
\bottomrule
\end{tabular}
\end{adjustbox}
\end{table*}

Spatial control maintains strong semantic alignment with the target prompt as preservation increases. Accumulated-residual control achieves smaller background changes while retaining competitive semantic alignment, whereas global control causes a substantial decline in semantic alignment as control strength increases.

\subsection{Localization diagnostics}
\label{app:localization-diagnostics}

\begin{figure*}[t]
    \centering
    \begingroup
\setlength{\tabcolsep}{2pt}
\setlength{\panelwidth}{.19\linewidth}
\begin{adjustbox}{max width=\linewidth}
\begin{tabular}{@{}ccccc@{}}
\scriptsize Source & \scriptsize $S_*=0$ & \scriptsize $T_*$ & \scriptsize Joint regions & \scriptsize Joint output \\[3pt]
\includegraphics[width=\panelwidth]{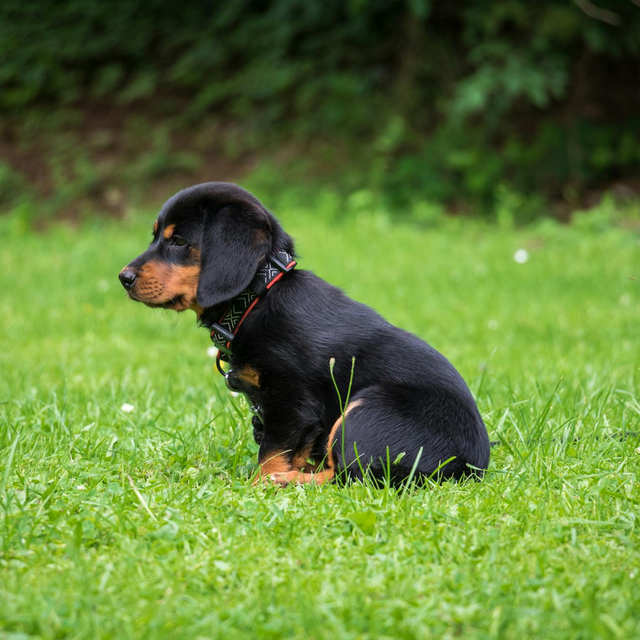} & \evidencepanel{\figuredir/dog_6_red_top_hat_pb_source_target_early_source.png}{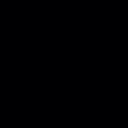} & \evidencepanel{\figuredir/dog_6_red_top_hat_pb_source_target_early_source.png}{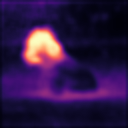} & \regionpanel{\figuredir/dog_6_red_top_hat_pb_source_target_early_source.png}{
\draw[regionband,line width=.45pt] (0.52362,1.00000) -- (0.52362,0.99213) -- (0.52362,0.98425) -- (0.52362,0.97638) -- (0.52362,0.96850) -- (0.51969,0.96457) -- (0.51575,0.96063) -- (0.51181,0.95669) -- (0.50394,0.95669) -- (0.49606,0.95669) -- (0.48819,0.95669) -- (0.48031,0.95669) -- (0.47638,0.95276) -- (0.47244,0.94882) -- (0.46457,0.94882) -- (0.46063,0.94488) -- (0.45669,0.94094) -- (0.44882,0.94094) -- (0.44094,0.94094) -- (0.43307,0.94094) -- (0.42520,0.94094) -- (0.41732,0.94094) -- (0.40945,0.94094) -- (0.40157,0.94094) -- (0.39764,0.94488) -- (0.39370,0.94882) -- (0.38583,0.94882) -- (0.38189,0.94488) -- (0.37795,0.94094) -- (0.37402,0.93701) -- (0.37008,0.93307) -- (0.36614,0.92913) -- (0.36614,0.92126) -- (0.36614,0.91339) -- (0.36614,0.90551) -- (0.36614,0.89764) -- (0.36614,0.88976) -- (0.36614,0.88189) -- (0.36220,0.87795) -- (0.35433,0.87795) -- (0.34646,0.87795) -- (0.34252,0.87402) -- (0.34252,0.86614) -- (0.34252,0.85827) -- (0.33858,0.85433) -- (0.33071,0.85433) -- (0.32283,0.85433) -- (0.31496,0.85433) -- (0.30709,0.85433) -- (0.29921,0.85433) -- (0.29134,0.85433) -- (0.28346,0.85433) -- (0.27953,0.85039) -- (0.27559,0.84646) -- (0.26772,0.84646) -- (0.25984,0.84646) -- (0.25197,0.84646) -- (0.24409,0.84646) -- (0.23622,0.84646) -- (0.22835,0.84646) -- (0.22047,0.84646) -- (0.21260,0.84646) -- (0.20866,0.85039) -- (0.20472,0.85433) -- (0.19685,0.85433) -- (0.19291,0.85827) -- (0.18898,0.86220) -- (0.18504,0.86614) -- (0.18504,0.87402) -- (0.18504,0.88189) -- (0.18504,0.88976) -- (0.18504,0.89764) -- (0.18504,0.90551) -- (0.18898,0.90945) -- (0.19291,0.91339) -- (0.19685,0.91732) -- (0.20472,0.91732) -- (0.21260,0.91732) -- (0.21654,0.92126) -- (0.21260,0.92520) -- (0.20866,0.92913) -- (0.20472,0.93307) -- (0.20079,0.93701) -- (0.20079,0.94488) -- (0.19685,0.94882) -- (0.18898,0.94882) -- (0.18110,0.94882) -- (0.17323,0.94882) -- (0.16535,0.94882) -- (0.15748,0.94882) -- (0.14961,0.94882) -- (0.14173,0.94882) -- (0.13780,0.94488) -- (0.13780,0.93701) -- (0.13780,0.92913) -- (0.13386,0.92520) -- (0.12992,0.92126) -- (0.12598,0.91732) -- (0.12205,0.91339) -- (0.11811,0.90945) -- (0.11024,0.90945) -- (0.10236,0.90945) -- (0.09449,0.90945) -- (0.08661,0.90945) -- (0.07874,0.90945) -- (0.07087,0.90945) -- (0.06299,0.90945) -- (0.05906,0.91339) -- (0.05512,0.91732) -- (0.05118,0.92126) -- (0.04724,0.92520) -- (0.04331,0.92126) -- (0.04331,0.91339) -- (0.03937,0.90945) -- (0.03150,0.90945) -- (0.02362,0.90945) -- (0.01575,0.90945) -- (0.00787,0.90945) -- (0.00000,0.90945);
\draw[regionband,line width=.45pt] (0.00000,0.41339) -- (0.00394,0.41732) -- (0.00394,0.42520) -- (0.00787,0.42913) -- (0.01181,0.43307) -- (0.01575,0.43701) -- (0.02362,0.43701) -- (0.03150,0.43701) -- (0.03543,0.44094) -- (0.03937,0.44488) -- (0.04724,0.44488) -- (0.05512,0.44488) -- (0.05906,0.44882) -- (0.06299,0.45276) -- (0.07087,0.45276) -- (0.07480,0.45669) -- (0.07480,0.46457) -- (0.07874,0.46850) -- (0.08661,0.46850) -- (0.09449,0.46850) -- (0.10236,0.46850) -- (0.11024,0.46850) -- (0.11811,0.46850) -- (0.12598,0.46850) -- (0.13386,0.46850) -- (0.14173,0.46850) -- (0.14961,0.46850) -- (0.15354,0.46457) -- (0.15748,0.46063) -- (0.16535,0.46063) -- (0.16929,0.46457) -- (0.16535,0.46850) -- (0.16142,0.47244) -- (0.16142,0.48031) -- (0.16142,0.48819) -- (0.15748,0.49213) -- (0.15354,0.49606) -- (0.15354,0.50394) -- (0.14961,0.50787) -- (0.14567,0.51181) -- (0.14567,0.51969) -- (0.14567,0.52756) -- (0.14173,0.53150) -- (0.13780,0.53543) -- (0.13780,0.54331) -- (0.13780,0.55118) -- (0.13780,0.55906) -- (0.13780,0.56693) -- (0.13780,0.57480) -- (0.13780,0.58268) -- (0.13780,0.59055) -- (0.13780,0.59843) -- (0.13780,0.60630) -- (0.14173,0.61024) -- (0.14567,0.61417) -- (0.14567,0.62205) -- (0.14567,0.62992) -- (0.14567,0.63780) -- (0.14173,0.64173) -- (0.13386,0.64173) -- (0.12598,0.64173) -- (0.11811,0.64173) -- (0.11024,0.64173) -- (0.10236,0.64173) -- (0.09449,0.64173) -- (0.08661,0.64173) -- (0.08268,0.64567) -- (0.08268,0.65354) -- (0.08268,0.66142) -- (0.08268,0.66929) -- (0.08268,0.67717) -- (0.08268,0.68504) -- (0.08268,0.69291) -- (0.08661,0.69685) -- (0.09055,0.70079) -- (0.09449,0.70472) -- (0.10236,0.70472) -- (0.11024,0.70472) -- (0.11417,0.70866) -- (0.11811,0.71260) -- (0.12598,0.71260) -- (0.12992,0.71654) -- (0.13386,0.72047) -- (0.13780,0.72441) -- (0.14173,0.72835) -- (0.14567,0.73228) -- (0.14961,0.73622) -- (0.15354,0.74016) -- (0.15354,0.74803) -- (0.15748,0.75197) -- (0.16142,0.75591) -- (0.16142,0.76378) -- (0.16535,0.76772) -- (0.16929,0.77165) -- (0.16929,0.77953) -- (0.17323,0.78346) -- (0.18110,0.78346) -- (0.18504,0.78740) -- (0.18898,0.79134) -- (0.19685,0.79134) -- (0.20472,0.79134) -- (0.20866,0.79528) -- (0.21260,0.79921) -- (0.22047,0.79921) -- (0.22441,0.80315) -- (0.22835,0.80709) -- (0.23622,0.80709) -- (0.24016,0.81102) -- (0.24409,0.81496) -- (0.25197,0.81496) -- (0.25984,0.81496) -- (0.26378,0.81890) -- (0.26772,0.82283) -- (0.27559,0.82283) -- (0.28346,0.82283) -- (0.29134,0.82283) -- (0.29921,0.82283) -- (0.30709,0.82283) -- (0.31496,0.82283) -- (0.32283,0.82283) -- (0.32677,0.82677) -- (0.33071,0.83071) -- (0.33858,0.83071) -- (0.34646,0.83071) -- (0.35433,0.83071) -- (0.36220,0.83071) -- (0.37008,0.83071) -- (0.37795,0.83071) -- (0.38583,0.83071) -- (0.39370,0.83071) -- (0.40157,0.83071) -- (0.40551,0.82677) -- (0.40945,0.82283) -- (0.41339,0.81890) -- (0.41732,0.81496) -- (0.42126,0.81102) -- (0.42520,0.80709) -- (0.42913,0.80315) -- (0.43307,0.79921) -- (0.43701,0.79528) -- (0.43701,0.78740) -- (0.44094,0.78346) -- (0.44488,0.77953) -- (0.44882,0.77559) -- (0.45276,0.77165) -- (0.45669,0.76772) -- (0.46063,0.76378) -- (0.46063,0.75591) -- (0.46457,0.75197) -- (0.46850,0.74803) -- (0.46850,0.74016) -- (0.46850,0.73228) -- (0.47244,0.72835) -- (0.47638,0.72441) -- (0.47638,0.71654) -- (0.48031,0.71260) -- (0.48425,0.70866) -- (0.48819,0.70472) -- (0.49213,0.70079) -- (0.49606,0.69685) -- (0.50000,0.69291) -- (0.50394,0.68898) -- (0.50787,0.68504) -- (0.50787,0.67717) -- (0.51181,0.67323) -- (0.51575,0.66929) -- (0.51575,0.66142) -- (0.51575,0.65354) -- (0.51969,0.64961) -- (0.52362,0.64567) -- (0.52362,0.63780) -- (0.52362,0.62992) -- (0.52756,0.62598) -- (0.53150,0.62205) -- (0.53150,0.61417) -- (0.53543,0.61024) -- (0.53937,0.60630) -- (0.54331,0.60236) -- (0.54724,0.59843) -- (0.55118,0.59449) -- (0.55512,0.59055) -- (0.55512,0.58268) -- (0.55906,0.57874) -- (0.56693,0.57874) -- (0.57087,0.57480) -- (0.57480,0.57087) -- (0.57874,0.56693) -- (0.58268,0.56299) -- (0.58661,0.55906) -- (0.59055,0.55512) -- (0.59449,0.55118) -- (0.59843,0.54724) -- (0.60236,0.54331) -- (0.60630,0.53937) -- (0.61024,0.53543) -- (0.61024,0.52756) -- (0.61417,0.52362) -- (0.61811,0.51969) -- (0.61811,0.51181) -- (0.61811,0.50394) -- (0.61811,0.49606) -- (0.61811,0.48819) -- (0.61811,0.48031) -- (0.61417,0.47638) -- (0.61024,0.47244) -- (0.60630,0.46850) -- (0.60236,0.46457) -- (0.59843,0.46063) -- (0.59449,0.45669) -- (0.59055,0.45276) -- (0.58268,0.45276) -- (0.57874,0.44882) -- (0.57480,0.44488) -- (0.56693,0.44488) -- (0.55906,0.44488) -- (0.55118,0.44488) -- (0.54331,0.44488) -- (0.53543,0.44488) -- (0.52756,0.44488) -- (0.52362,0.44882) -- (0.51969,0.45276) -- (0.51181,0.45276) -- (0.50394,0.45276) -- (0.49606,0.45276) -- (0.49213,0.44882) -- (0.48819,0.44488) -- (0.48425,0.44094) -- (0.48425,0.43307) -- (0.48425,0.42520) -- (0.48425,0.41732) -- (0.48425,0.40945) -- (0.48425,0.40157) -- (0.48425,0.39370) -- (0.48031,0.38976) -- (0.47638,0.38583) -- (0.47638,0.37795) -- (0.47244,0.37402) -- (0.46850,0.37008) -- (0.46457,0.36614) -- (0.46063,0.36220) -- (0.45669,0.35827) -- (0.45276,0.35433) -- (0.45669,0.35039) -- (0.46063,0.34646) -- (0.46457,0.34252) -- (0.47244,0.34252) -- (0.47638,0.34646) -- (0.48031,0.35039) -- (0.48425,0.35433) -- (0.48425,0.36220) -- (0.48425,0.37008) -- (0.48819,0.37402) -- (0.49213,0.37795) -- (0.49213,0.38583) -- (0.49606,0.38976) -- (0.50000,0.39370) -- (0.50394,0.39764) -- (0.51181,0.39764) -- (0.51969,0.39764) -- (0.52756,0.39764) -- (0.53543,0.39764) -- (0.54331,0.39764) -- (0.55118,0.39764) -- (0.55512,0.39370) -- (0.55906,0.38976) -- (0.56693,0.38976) -- (0.57087,0.38583) -- (0.57480,0.38189) -- (0.57874,0.37795) -- (0.58268,0.37402) -- (0.58661,0.37008) -- (0.58661,0.36220) -- (0.58661,0.35433) -- (0.58661,0.34646) -- (0.58661,0.33858) -- (0.58661,0.33071) -- (0.58661,0.32283) -- (0.59055,0.31890) -- (0.59843,0.31890) -- (0.60630,0.31890) -- (0.61024,0.31496) -- (0.61417,0.31102) -- (0.62205,0.31102) -- (0.62992,0.31102) -- (0.63780,0.31102) -- (0.64567,0.31102) -- (0.65354,0.31102) -- (0.66142,0.31102) -- (0.66929,0.31102) -- (0.67323,0.31496) -- (0.67717,0.31890) -- (0.68504,0.31890) -- (0.69291,0.31890) -- (0.70079,0.31890) -- (0.70866,0.31890) -- (0.71654,0.31890) -- (0.72441,0.31890) -- (0.72835,0.32283) -- (0.73228,0.32677) -- (0.73622,0.33071) -- (0.73622,0.33858) -- (0.73622,0.34646) -- (0.73622,0.35433) -- (0.73622,0.36220) -- (0.73622,0.37008) -- (0.73228,0.37402) -- (0.72835,0.37795) -- (0.72835,0.38583) -- (0.72441,0.38976) -- (0.72047,0.39370) -- (0.72047,0.40157) -- (0.72047,0.40945) -- (0.72047,0.41732) -- (0.72047,0.42520) -- (0.72047,0.43307) -- (0.72047,0.44094) -- (0.72047,0.44882) -- (0.72047,0.45669) -- (0.72047,0.46457) -- (0.72441,0.46850) -- (0.73228,0.46850) -- (0.74016,0.46850) -- (0.74803,0.46850) -- (0.75591,0.46850) -- (0.76378,0.46850) -- (0.76772,0.46457) -- (0.77165,0.46063) -- (0.77953,0.46063) -- (0.78740,0.46063) -- (0.79528,0.46063) -- (0.80315,0.46063) -- (0.80709,0.45669) -- (0.81102,0.45276) -- (0.81496,0.44882) -- (0.81890,0.44488) -- (0.82677,0.44488) -- (0.83465,0.44488) -- (0.83858,0.44882) -- (0.84252,0.45276) -- (0.84646,0.45669) -- (0.85039,0.46063) -- (0.85827,0.46063) -- (0.86614,0.46063) -- (0.87008,0.46457) -- (0.87402,0.46850) -- (0.88189,0.46850) -- (0.88976,0.46850) -- (0.89764,0.46850) -- (0.90551,0.46850) -- (0.91339,0.46850) -- (0.92126,0.46850) -- (0.92913,0.46850) -- (0.93701,0.46850) -- (0.94488,0.46850) -- (0.95276,0.46850) -- (0.96063,0.46850) -- (0.96850,0.46850) -- (0.97638,0.46850) -- (0.98425,0.46850) -- (0.99213,0.46850) -- (0.99606,0.46457) -- (1.00000,0.46063);
\draw[regionband,line width=.45pt] (1.00000,0.18504) -- (0.99213,0.18504) -- (0.98425,0.18504) -- (0.97638,0.18504) -- (0.96850,0.18504) -- (0.96063,0.18504) -- (0.95276,0.18504) -- (0.94488,0.18504) -- (0.93701,0.18504) -- (0.92913,0.18504) -- (0.92126,0.18504) -- (0.91339,0.18504) -- (0.90551,0.18504) -- (0.89764,0.18504) -- (0.88976,0.18504) -- (0.88189,0.18504) -- (0.87402,0.18504) -- (0.86614,0.18504) -- (0.85827,0.18504) -- (0.85039,0.18504) -- (0.84646,0.18898) -- (0.84252,0.19291) -- (0.83465,0.19291) -- (0.82677,0.19291) -- (0.81890,0.19291) -- (0.81102,0.19291) -- (0.80315,0.19291) -- (0.79528,0.19291) -- (0.78740,0.19291) -- (0.77953,0.19291) -- (0.77165,0.19291) -- (0.76378,0.19291) -- (0.75591,0.19291) -- (0.75197,0.18898) -- (0.74803,0.18504) -- (0.74016,0.18504) -- (0.73228,0.18504) -- (0.72441,0.18504) -- (0.71654,0.18504) -- (0.70866,0.18504) -- (0.70079,0.18504) -- (0.69291,0.18504) -- (0.68504,0.18504) -- (0.67717,0.18504) -- (0.66929,0.18504) -- (0.66535,0.18110) -- (0.66142,0.17717) -- (0.65354,0.17717) -- (0.64567,0.17717) -- (0.63780,0.17717) -- (0.62992,0.17717) -- (0.62205,0.17717) -- (0.61417,0.17717) -- (0.60630,0.17717) -- (0.59843,0.17717) -- (0.59055,0.17717) -- (0.58268,0.17717) -- (0.57874,0.17323) -- (0.57480,0.16929) -- (0.56693,0.16929) -- (0.55906,0.16929) -- (0.55118,0.16929) -- (0.54331,0.16929) -- (0.53543,0.16929) -- (0.52756,0.16929) -- (0.51969,0.16929) -- (0.51181,0.16929) -- (0.50394,0.16929) -- (0.49606,0.16929) -- (0.48819,0.16929) -- (0.48031,0.16929) -- (0.47244,0.16929) -- (0.46457,0.16929) -- (0.45669,0.16929) -- (0.44882,0.16929) -- (0.44094,0.16929) -- (0.43307,0.16929) -- (0.42520,0.16929) -- (0.41732,0.16929) -- (0.41339,0.17323) -- (0.40945,0.17717) -- (0.40157,0.17717) -- (0.39370,0.17717) -- (0.38583,0.17717) -- (0.38189,0.18110) -- (0.37795,0.18504) -- (0.37008,0.18504) -- (0.36220,0.18504) -- (0.35433,0.18504) -- (0.34646,0.18504) -- (0.34252,0.18898) -- (0.33858,0.19291) -- (0.33071,0.19291) -- (0.32283,0.19291) -- (0.31496,0.19291) -- (0.30709,0.19291) -- (0.29921,0.19291) -- (0.29134,0.19291) -- (0.28346,0.19291) -- (0.27559,0.19291) -- (0.26772,0.19291) -- (0.25984,0.19291) -- (0.25591,0.19685) -- (0.25197,0.20079) -- (0.24409,0.20079) -- (0.23622,0.20079) -- (0.22835,0.20079) -- (0.22047,0.20079) -- (0.21260,0.20079) -- (0.20472,0.20079) -- (0.20079,0.20472) -- (0.19685,0.20866) -- (0.18898,0.20866) -- (0.18110,0.20866) -- (0.17323,0.20866) -- (0.16535,0.20866) -- (0.15748,0.20866) -- (0.14961,0.20866) -- (0.14173,0.20866) -- (0.13386,0.20866) -- (0.12598,0.20866) -- (0.11811,0.20866) -- (0.11024,0.20866) -- (0.10236,0.20866) -- (0.09449,0.20866) -- (0.08661,0.20866) -- (0.08268,0.21260) -- (0.07874,0.21654) -- (0.07087,0.21654) -- (0.06299,0.21654) -- (0.05512,0.21654) -- (0.04724,0.21654) -- (0.03937,0.21654) -- (0.03150,0.21654) -- (0.02362,0.21654) -- (0.01575,0.21654) -- (0.01181,0.22047) -- (0.00787,0.22441) -- (0.00394,0.22835) -- (0.00394,0.23622) -- (0.00394,0.24409) -- (0.00000,0.24803);
\draw[regioncore,line width=.45pt] (0.27953,0.78740) -- (0.28346,0.78871) -- (0.29134,0.79134) -- (0.29921,0.79134) -- (0.30709,0.79134) -- (0.31496,0.79134) -- (0.32283,0.79134) -- (0.33071,0.79134) -- (0.33858,0.79134) -- (0.34646,0.79134) -- (0.35433,0.79134) -- (0.36220,0.79134) -- (0.37008,0.78871) -- (0.37402,0.78740) -- (0.37795,0.78609) -- (0.38583,0.78084) -- (0.38780,0.77953) -- (0.39370,0.77559) -- (0.39764,0.77165) -- (0.40157,0.76772) -- (0.40551,0.76378) -- (0.40945,0.75984) -- (0.41339,0.75591) -- (0.41732,0.75000) -- (0.41864,0.74803) -- (0.42388,0.74016) -- (0.42520,0.73819) -- (0.42913,0.73228) -- (0.43307,0.72638) -- (0.43438,0.72441) -- (0.43963,0.71654) -- (0.44094,0.71260) -- (0.44226,0.70866) -- (0.44751,0.70079) -- (0.44882,0.69882) -- (0.45276,0.69291) -- (0.45669,0.68898) -- (0.46063,0.68504) -- (0.46457,0.68110) -- (0.46850,0.67717) -- (0.47244,0.67126) -- (0.47375,0.66929) -- (0.47900,0.66142) -- (0.48031,0.65945) -- (0.48425,0.65354) -- (0.48819,0.64764) -- (0.48950,0.64567) -- (0.49213,0.63780) -- (0.49213,0.62992) -- (0.49213,0.62205) -- (0.49475,0.61417) -- (0.49606,0.61024) -- (0.49738,0.60630) -- (0.50000,0.59843) -- (0.50262,0.59055) -- (0.50394,0.58661) -- (0.50525,0.58268) -- (0.50787,0.57480) -- (0.50787,0.56693) -- (0.50787,0.55906) -- (0.50787,0.55118) -- (0.50525,0.54331) -- (0.50394,0.54134) -- (0.50000,0.53543) -- (0.49606,0.53150) -- (0.49213,0.52756) -- (0.48819,0.52362) -- (0.48228,0.51969) -- (0.48031,0.51837) -- (0.47244,0.51575) -- (0.46457,0.51312) -- (0.46063,0.51181) -- (0.45669,0.51050) -- (0.44882,0.50787) -- (0.44094,0.50787) -- (0.43307,0.50525) -- (0.42913,0.50394) -- (0.42520,0.50262) -- (0.41732,0.49738) -- (0.41339,0.49606) -- (0.40945,0.49475) -- (0.40157,0.48950) -- (0.39764,0.48819) -- (0.39370,0.48688) -- (0.38583,0.48425) -- (0.37795,0.48163) -- (0.37402,0.48031) -- (0.37008,0.47900) -- (0.36220,0.47638) -- (0.35433,0.47638) -- (0.34646,0.47900) -- (0.34252,0.48031) -- (0.33858,0.48163) -- (0.33071,0.48425) -- (0.32283,0.48425) -- (0.31496,0.48425) -- (0.30709,0.48425) -- (0.29921,0.48425) -- (0.29134,0.48425) -- (0.28346,0.48425) -- (0.27559,0.48425) -- (0.26772,0.48425) -- (0.25984,0.48425) -- (0.25197,0.48688) -- (0.24803,0.48819) -- (0.24409,0.48950) -- (0.23622,0.49213) -- (0.22835,0.49213) -- (0.22047,0.49475) -- (0.21850,0.49606) -- (0.21260,0.50000) -- (0.20866,0.50394) -- (0.20472,0.50787) -- (0.20079,0.51181) -- (0.19685,0.51575) -- (0.19291,0.51969) -- (0.18898,0.52362) -- (0.18504,0.52756) -- (0.18110,0.53346) -- (0.17979,0.53543) -- (0.17717,0.54331) -- (0.17454,0.55118) -- (0.17323,0.55512) -- (0.17192,0.55906) -- (0.16929,0.56693) -- (0.16929,0.57480) -- (0.17192,0.58268) -- (0.17323,0.58661) -- (0.17454,0.59055) -- (0.17717,0.59843) -- (0.17717,0.60630) -- (0.17979,0.61417) -- (0.18110,0.61811) -- (0.18241,0.62205) -- (0.18504,0.62992) -- (0.18504,0.63780) -- (0.18504,0.64567) -- (0.18766,0.65354) -- (0.18898,0.65748) -- (0.19029,0.66142) -- (0.19291,0.66929) -- (0.19291,0.67717) -- (0.19291,0.68504) -- (0.19291,0.69291) -- (0.19554,0.70079) -- (0.19685,0.70276) -- (0.20079,0.70866) -- (0.20472,0.71457) -- (0.20604,0.71654) -- (0.21129,0.72441) -- (0.21260,0.72835) -- (0.21391,0.73228) -- (0.21916,0.74016) -- (0.22047,0.74213) -- (0.22441,0.74803) -- (0.22835,0.75197) -- (0.23228,0.75591) -- (0.23622,0.75984) -- (0.24016,0.76378) -- (0.24409,0.76772) -- (0.25000,0.77165) -- (0.25197,0.77297) -- (0.25984,0.77822) -- (0.26378,0.77953) -- (0.26772,0.78084) -- (0.27559,0.78609) -- (0.27953,0.78740);
} & \includegraphics[width=\panelwidth]{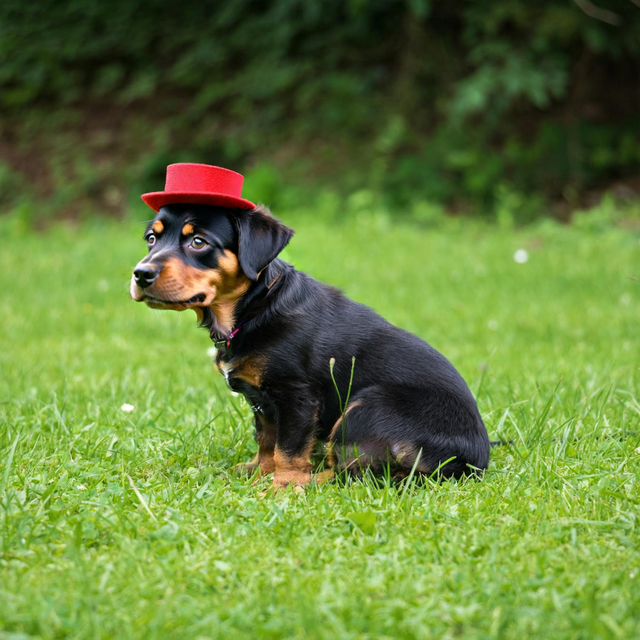} \\[2pt]
\multicolumn{5}{c}{\scriptsize\itshape A \textcolor{red}{dog} sitting on grass\quad$\rightarrow$\quad A \textcolor{green!55!black}{dog wearing a red top hat} sitting on grass} \\[7pt]
\end{tabular}
\end{adjustbox}
\endgroup
    \caption{Localization for pure addition. Target evidence identifies the region for a red top hat. Heatmaps show source and target evidence on a common $[0,1]$ scale. Magenta and cyan contours mark the $0.5$ boundaries of the editing core $C$ and core-plus-band field $P$, respectively. Red and green highlight source and target concepts in shortened prompts.}
    \label{fig:localization-addition}
\end{figure*}

Figure~\ref{fig:localization-addition} illustrates how target evidence supports pure addition. With an empty source concept set, the editing region is determined by target attention, which extends above the dog's head to accommodate the new hat. The resulting control regions provide space for the requested addition while preserving the surrounding grass. The raw output adds a recognizable red top hat, demonstrating that early target evidence can localize content introduced during editing.

\begin{figure*}[t]
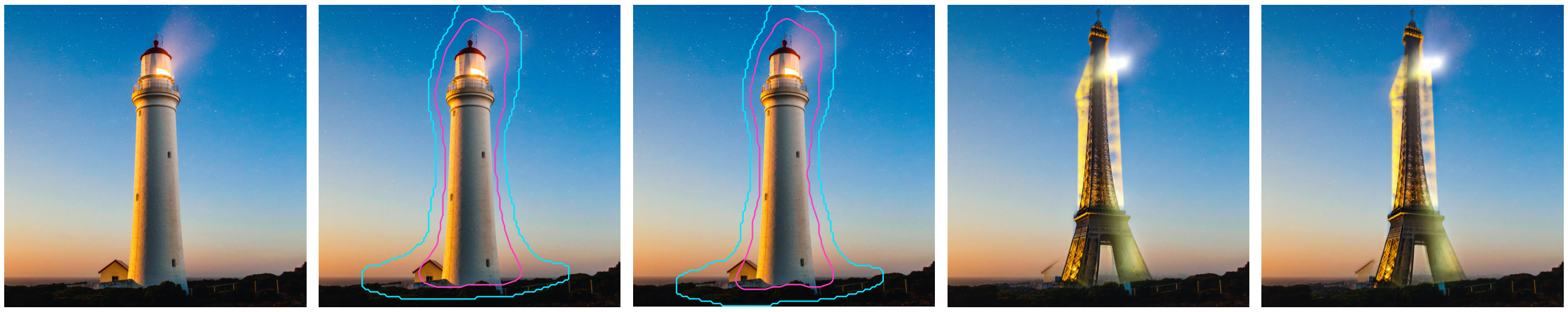

    \centering
    \begingroup
\setlength{\tabcolsep}{2pt}
\setlength{\panelwidth}{.19\linewidth}
\begin{adjustbox}{max width=\linewidth}
\begin{tabular}{@{}ccccc@{}}
\scriptsize Source & \scriptsize Early regions & \scriptsize Scout regions & \scriptsize Early output & \scriptsize Scout output \\
\end{tabular}
\end{adjustbox}
\endgroup
    \caption{Control regions and raw outputs from early joint and full-scout localization. Magenta and cyan contours mark the $0.5$ boundaries of the editing core $C$ and core-plus-band field $P$, respectively. Red and green highlight source and target concepts in shortened prompts.}
    \label{fig:localization-scout}
\end{figure*}

We then compare early joint and full-scout localization while keeping early source evidence and downstream editing settings fixed. Figure~\ref{fig:localization-scout} shows their control regions and raw outputs for replacing a lighthouse with the Eiffel Tower. The two strategies produce similar spatial coverage and editing results, both supporting the tower replacement. This example complements the close alignment and preservation scores in Table~\ref{\paperlabelprefix tab:support}.

\subsection{Support robustness}
\label{app:support-robustness}

We compare frozen attention-collection windows $w\in\{2,4,6,8\}$ with an online variant initialized at $w=6$, using the full benchmark and raw outputs. Online support refreshes at one-based editing steps 9, 13, 17, 21, and 25. Source evidence retains historical maxima, and target evidence uses an exponential moving average with recent-evidence weight 0.5. Changing $w$ jointly changes evidence collection and control onset. Table~\ref{\paperlabelprefix tab:robust} in the main text reports the results.

\end{document}